%% file: 2026_Accepted_Manuscript.tex
\documentclass[lettersize,journal]{IEEEtran}
\usepackage{amsmath,amsfonts,amssymb,amsthm}
\usepackage{svg}
\usepackage{algorithmic}
\usepackage{algorithm}
\usepackage{array}
\usepackage{booktabs} 
\usepackage[caption=false,font=normalsize,labelfont=sf,textfont=sf]{subfig}
\usepackage{textcomp}
\usepackage{stfloats}
\usepackage{url}
\usepackage{verbatim}
\usepackage{graphicx}
\usepackage{color}
\usepackage{cite}
\usepackage{comment}
\usepackage{multicol,multirow}
\usepackage{mathtools,nccmath}
\usepackage{textcomp,gensymb}
\usepackage{soul}
\renewcommand{\hl}[1]{#1}
\usepackage{xcolor}
\sethlcolor{yellow}
\usepackage{adjustbox}

\input{inc/definitions.tex}
\usepackage{cleveref}

\crefname{equation}{}{} 
\crefname{lemma}{Lemma}{Lemmas}
\crefname{theorem}{Theorem}{Theorems}
\crefname{table}{Table}{Tables}
\crefname{figure}{Fig.}{Figs.}
\crefname{remark}{Remark}{Remarks}
\crefname{assumption}{Assumption}{Assumptions}
\crefname{section}{Section}{Sections}
\crefname{definition}{Definition}{Definitions}
\crefname{algorithm}{Algorithm}{Algorithms}
\crefname{proposition}{Proposition}{Propositions}
\crefname{appendix}{Appendix}{Appendices}

\def \pan#1 { {\color{cyan} \textsf{Pan: #1}} }

\title{A Modular Cable-Driven Pelvic Robot for Rehabilitation Training: Design, Adaptive Control, and \textcolor{black}{Preliminary} Biomechanical Characterization}

\author{Oluwasegun T. Akinniyi, \IEEEmembership{Graduate Student Member,~IEEE}, Yun Chen, \IEEEmembership{Graduate Student Member,~IEEE}, Pan Zhao, \IEEEmembership{Member,~IEEE}, Dario Martelli, Qiang Zhang$^{*}$, \IEEEmembership{Member,~IEEE}
\vspace{-10mm}

\thanks{*This work was supported by the Startup Fund at the University of Alabama. Corresponding author: Qiang Zhang ({\tt\small qiang.zhang@ua.edu}).}
\thanks{O. T. Akinniyi, Y. Chen, and Q. Zhang are with the Department of Mechanical Engineering, the University of Alabama, Tuscaloosa, AL 35401, USA. Q. Zhang is also with the Department of Chemical and Biological Engineering, the University of Alabama, Tuscaloosa, AL 35401, USA. P. Zhao is with the Department of Aerospace Engineering and Mechanics, the University of Alabama, Tuscaloosa, AL 35401, USA. D. Martelli is with the Orthopedics/Sports Medicine Department,  MedStar Health Research Institute, Baltimore, MD 21218, USA.}}

\begin{document}
\maketitle


\begin{abstract}
\textcolor{black}{Accurate and robust interaction-force regulation is essential for cable-driven robot-assisted rehabilitation but remains challenging because of model uncertainty, end-effector compliance, and subject-induced disturbances. This study presents a novel $\mathcal{L}_1$ adaptive controller (\loneAC) for a modular cable-driven pelvic robot (CPR) that delivers waist-pull perturbations up to 180~N and enables rapid reconfiguration for anteroposterior and mediolateral perturbations. The controller augments full-state feedback control with reference input (FSFRI) to improve disturbance compensation and force-tracking robustness. Rigorous analysis was provided to guarantee the controller stability. \hl{The force-tracking performance of FSFRI+$\mathcal{L}_1$AC was evaluated in simulation and in experiments involving fixed rigid and semi-rigid objects, human standing, and walking with gait-cadence-based perturbations.} \hl{During static standing, FSFRI+$\mathcal{L}_1$AC achieved a mean NRMSE of 9.09 $\pm$ 1.12\%, compared with 10.80 $\pm$ 1.23\% for FSFRI and 9.80 $\pm$ 1.10\% for $H_{\infty}$ controllers, respectively.} 
During treadmill walking, it significantly reduced force tracking error relative to FSFRI by 14.0\%. \hl{Preliminary biomechanical results showed that mean step time was approximately 6.1\% lower under high-force perturbations than during free walking.} These results demonstrate that the proposed system can provide reliable force-regulated pelvic perturbations for balance assessment and rehabilitation research.}
\end{abstract}

\vspace{-2mm}

\vspace{-3mm}
\section{Introduction}
\IEEEPARstart{M}{obility-related} \textcolor{black}{disabilities, many of which arise from neurological disorders, affect millions of people worldwide. Repeated and task-oriented rehabilitation can help individuals recover motor function, but conventional therapy often requires substantial time, labor, and specialized expertise \cite{babaiasl2016review}. To address these limitations, rehabilitation robots have been developed to provide customized, intensive, and repetitive training tailored to different therapeutic goals \cite{xie2024cable}.}

\textcolor{black}{Rehabilitation robots use various power transmission mechanisms, including ball screws, cables, and gears \cite{Gopura2016}. Among them, cable-driven rehabilitation robots (CRRs) are attractive because of their simple structure, low inertia, high payload-to-weight ratio, and ease of reconfiguration \cite{du2015dynamic}. These advantages have stimulated growing interest in CRRs \cite{shoaib2021cable}. Based on their mechanical structure, CRRs can be broadly classified as exoskeleton-based or end-effector-based systems \cite{maciejasz2014survey}. These systems have been developed for upper-limb, lower-limb, and waist rehabilitation applications \cite{shoaib2021cable}.}
\textcolor{black}{End-effector-based cable-driven pelvic robots (CPRs) apply waist-pull forces (perturbations) to the pelvic region or provide pelvic force assistance during rehabilitation, depending on the intended use.} \textcolor{black}{Their application encompasses human gait adaptation and pelvic force augmentation \cite{vashista2015locomotor}, physical perturbation \cite{martelli2015direction}, and rehabilitation \cite{martelli2021acute}.} \textcolor{black}{Because CPRs directly interact with users through a waist-belt end effector, their control strategy is central to performance and safety.} \textcolor{black}{Effective control must regulate the applied force within safe operating limits and remain reliable despite model uncertainty, time-varying dynamics, and human-induced disturbances.} \textcolor{black}{These requirements call for an appropriate balance among adaptability, robustness, and smooth control action.}

\textcolor{black}{\hl{To improve force control in cable-driven robots, prior studies have explored cable-tension-based contact detection and external force and torque estimation \cite{gao2025enhancing}.}} \textcolor{black}{Despite these efforts, compensating for human-induced and time-varying disturbances remains a significant challenge, particularly during dynamic tasks such as walking, when users introduce rapid, unexpected disturbances at the end-effector.} \textcolor{black}{To mitigate these effects, various control strategies have been proposed to regulate human--robot interaction and improve force-tracking control under uncertain and dynamic operating conditions.} \textcolor{black}{\hl{Adaptive assistance has been implemented in a cable-driven rehabilitation robot to adjust the balance between movement error and robotic assistance according to user performance \cite{Li_2026}.}} \textcolor{black}{\hl{Hybrid position--force control coordinates end-effector pose and cable-tension distribution through length- and force-controlled cable sets in overconstrained cable-driven parallel robots \cite{Zoffoli_2025}. Robust sliding-mode control has also been investigated to improve trajectory tracking under dynamic uncertainties and external disturbances in cable-driven parallel robots \cite{Gholipour_2025}.}} \textcolor{black}{In addition, fuzzy sliding-mode control methods have demonstrated robustness to external disturbances and unmodeled dynamics in exoskeleton-based systems \cite{rahmani2019upper}.} \textcolor{black}{\hl{Admittance-based control has been applied to active training with a cable-driven parallel rehabilitation robot, providing resistance along prescribed trajectories and compliant guidance \cite{Zhang_2025}}.}

Most existing CPRs employ proportional--integral--derivative (PID) control for end-effector force regulation \cite{bhat2019analysis,vashista2014active,tan2020bump,chen2019design, gonabadi2020system}, with some studies incorporating quadratic programming or supervisory strategies to improve performance \cite{vashista2014active, simha2019mechatronic}. However, PID control exhibits notable limitations in dynamic human--robot interaction environments, where unpredictable motions and external disturbances can compromise stability \cite{sung1996limitations}. These limitations stem from noise sensitivity, limited adaptability, and weak disturbance rejection, which are further amplified in realistic experimental settings. In contrast, adaptive control adjusts system parameters in real-time, enabling improved robustness, disturbance rejection, and interaction safety. \hl{Adaptive control has been investigated in \textcolor{blue}{CPR} simulations \cite{Mobayen_2026} and waist rehabilitation experiments \cite{chen2019design}. However, its application to force tracking during walking perturbations with CPRs remains limited.}

\begin{figure*}[htp]
      \centering
    \includegraphics[width= 0.95\linewidth]{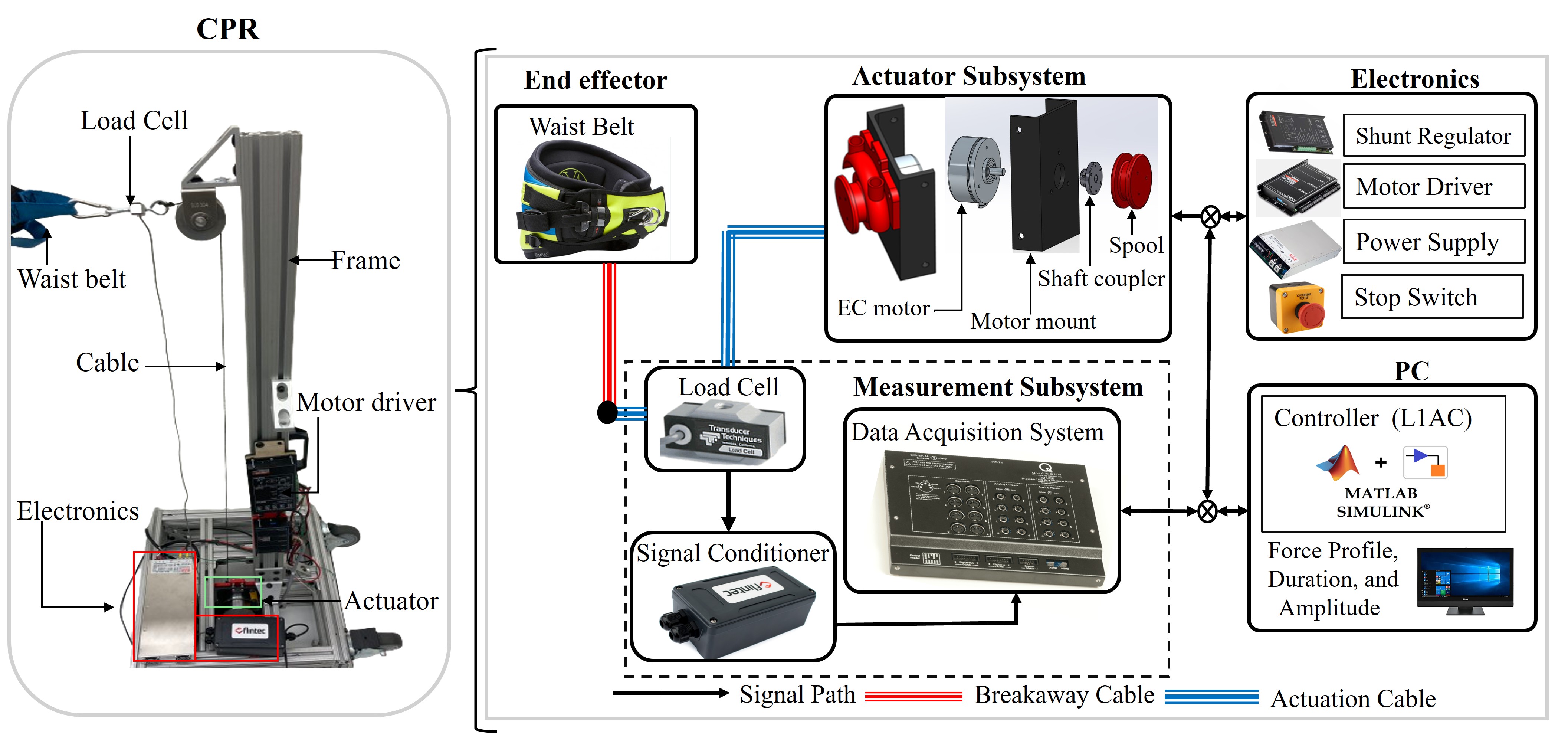}
    \vspace{-4 mm}
    \caption {System architecture of the CPR, illustrating the end-effector, actuator, measurement, electronics, and control subsystems. The applied waist-pull force is transmitted through the actuation cable and measured in-line using a load cell, whose output is conditioned, digitized, and fed back to the adaptive controller for real-time force regulation. Signal, breakaway, and actuation cable pathways are indicated for clarity.}
    \vspace{-5 mm}
    \label{fig: system block diagram}
\end{figure*}

Preliminary design and pilot testing of our end-effector-based CPR is presented in \cite{akinniyi2024development, akinniyi2025lower}. This study builds on that work by implementing a novel \lonew adaptive controller (\loneAC) \cite{naira2010l1book-pz} on the previously developed CPR, now enhanced with a gait sensing system and additional biomechanical measurement tools, including electromyography and VICON motion capture systems. The controller was developed and evaluated in simulation and experiment. \hl{In simulation, FSFRI+$\mathcal{L}_1$AC was compared with traditional PID, full-state feedback with reference input (FSFRI), and $H_{\infty}$ controllers. In static experiments, FSFRI+$\mathcal{L}_1$AC was compared with FSFRI and $H_{\infty}$ using a fixed rigid object, fixed semi-rigid object, and human subjects during standing.} The system was further used for \hl{walking experiments with gait-cadence-based perturbations}, in which varying levels of waist-pull perturbations were applied while electromyographic and lower-limb kinematic data were recorded and analyzed to characterize biomechanical and neuromechanical responses to external perturbations. The contributions of this study are as follows: \\
\indent 1) We developed an  \loneAC \hspace{0.1cm} for accurate force trajectory tracking and control in intricate human-robot interactions, effectively managing unpredictable disturbances from users during experiments and rehabilitation sessions;
2) \hl{We demonstrated improved force-tracking accuracy by adding $\mathcal{L}_1$ adaptive compensation to the FSFRI baseline in simulations and experiments}; 3) We integrated \loneAC~ into a modular CPR to enable reliable, low-latency perturbation delivery to human subjects' \textcolor{black}{pelvis}, facilitating quantitative investigation of neuromechanical responses during walking.

{\it Notations}: In this paper, we use $\mathbb{R}$, $\mathbb{R}_+$ and $\mbZ_+$ to denote the set of real, non-negative real, and non-negative integer numbers, respectively. $\mathbb{R}^n$ and  $\mathbb{R}^{m\times n}$ represent the $n$-dimensional real vector space and the set of real $m$ by $n$ matrices, respectively. $\mbZ_i$ and $\mbZ_1^n$ denote the integer sets $\{i, i+1, \cdots\}$ and $\{1, 2,\cdots,n\}$, respectively. $I$ and $0$ denote an identity matrix and a zero matrix of compatible dimensions. $\norm{\cdot}$ and $\norm{\cdot}_\infty$ represent the $2$-norm and $\infty$-norm of a vector or a matrix, respectively. 

\vspace{-1mm}
\section{DESIGN DESCRIPTION}

\subsection{Mechanical Structure Design and Actuation Unit} 
\textcolor{black}{As shown in Fig. \ref{fig: system block diagram},} the CPR support framework is fabricated with a T-slotted extruded aluminum frame (80/20, IN, USA), with the actuation unit and pulley system attached to it. 
\textcolor{black}{The robot features a modular design, enabling easy assembly and disassembly of its components. The actuation 
 unit is enclosed in a 3D-printed case and mounted on the support framework, while the instrumentation, pulley system, cable, and load cell are all detachable. The frame can be affixed to a wall or clamped onto a rigid structure. These design features support anterior-posterior and lateral-medial perturbations, as well as gait training experiments, making the system suitable for both laboratory and clinical applications.}

Force profiles are generated on a computer system running a customized Matlab Simulink program (MathWorks, Natick, MA, USA), and sent as actuation signals to the actuator (EC 90, Maxon Group, Switzerland) through a motor driver (ESCON 70/10, Maxon Group, Switzerland) and a data acquisition system (DAQ) (Quanser Q8-USB, ON, Canada). To help dissipate excess current produced during actuator braking, a shunt regulator (DRS 70/30, Maxon Group, Switzerland) was connected in series with the motor driver and the power supply. A cable with a 1.1 mm diameter and a breaking strength of 890 N is wound around the shaft coupler of the actuator and passed through an adjustable pulley to one end of a load cell. To prevent the cable from tangling during the actuator operation, a 3D-printed spool cover is fixed around the motor shaft and attached to a 3D-printed motor mount casing.

\vspace{-2 mm}
\subsection{Sensor System}
Force measurements were taken using a lightweight load cell (MLP-50, Transducer Techniques, CA, USA), with a signal conditioner (Flintec EA250 analog amplifier, MA, USA) filtering and amplifying the load cell’s analog voltage readings. The output of the signal conditioner is acquired by a computer system through a DAQ. The sensor system and its circuitry are powered using a 24V DC power supply. One end of the load cell is attached to the end-effector (waist belt), while the robot's cable is connected to the other end of the load cell. This setup minimises oscillations from cable movement, thereby reducing noise in the load cell measurements. A similar setup was used in \cite{gonabadi2020system} while another study positioned the load cell between the robot cable \cite{simha2019mechatronic}. Fig. \ref{fig: system block diagram} illustrates the CPR block diagram. In the MATLAB Simulink environment, the experimenter inputs the perturbation force magnitudes, which are then converted into voltage signals to drive the CPR actuator. The actuator’s rotation generates a pull force through the cable, applied to the subject’s waist belt. A load cell, placed in series with the cable and waist belt, ensures consistent force tracking and regulation by the controller. \\
\indent To ensure safety during the operation of the CPR, a breakaway rope which acts as a mechanical fuse, is connected in series with the actuator cable. This rope is designed to break at 250 N, preventing the subject from experiencing dangerous force magnitudes. Additionally, an emergency stop switch is available for both the subject and the experimenter to disconnect the system from the power source in case of a malfunction. Software safety bounds are also incorporated into the system design, preventing the controller from sending voltage signals above specified thresholds to the actuator.

\vspace{-2 mm}
\section{SYSTEM IDENTIFICATION}
\subsection{Load Cell Calibration}
\begin{figure}
    \centering
    \includegraphics[width=0.98\linewidth]{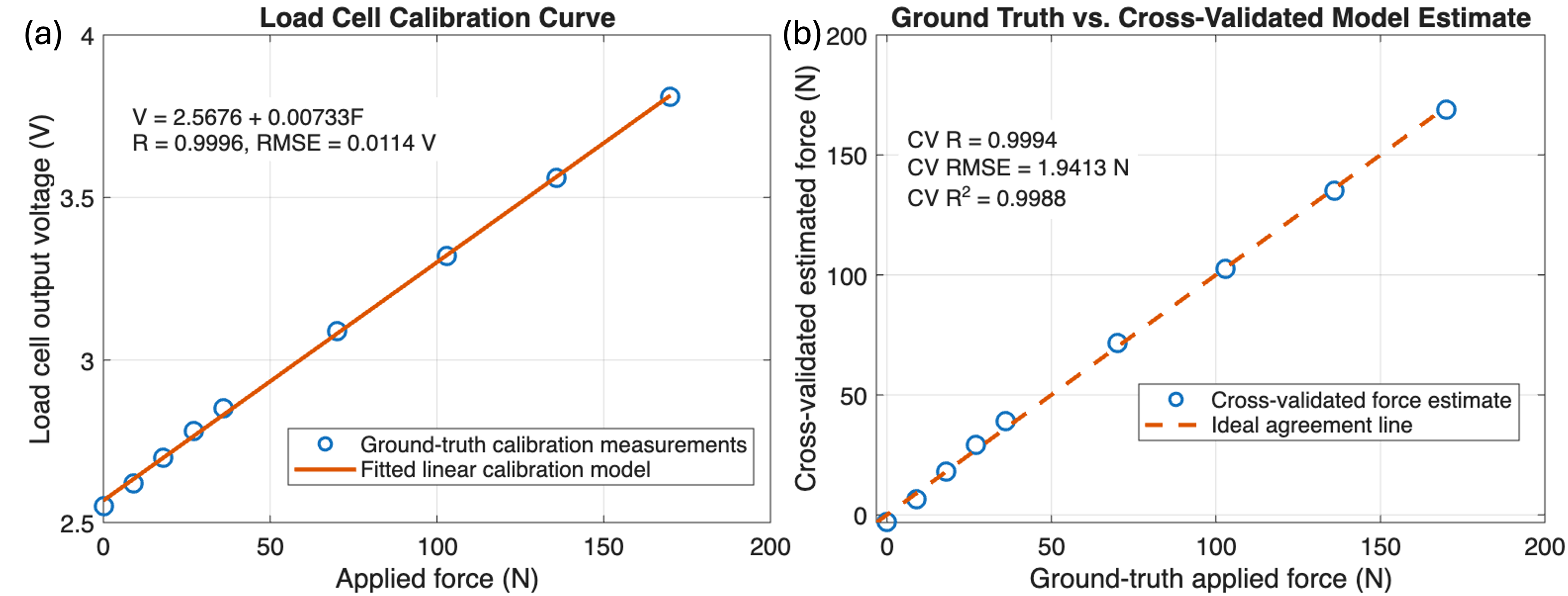}
    \vspace{-3 mm}
    \caption{\textcolor{black}{Load cell measurement calibration results. (a) Fitted a calibration model with the ground-truth calibration measurements. (b) Ground-truth applied force versus the cross-validated model-estimated force.}}
    \vspace{-1 mm}
    \label{fig:mj_figure2}
\end{figure}

A calibration experiment was conducted to ensure accurate force measurements from the load cell. The aim of this experiment is to ensure precise measurement of the waist-pull force applied at the subject's pelvis. \textcolor{black}{The load cell was calibrated by applying known external forces and recording the corresponding output voltages. A linear least-squares calibration model was used to describe the relationship between the applied force and the measured voltage, as shown in Fig. \ref{fig:mj_figure2} (a). To evaluate the robustness of the calibration model, leave-one-out cross-validation was performed, where each calibration point was sequentially excluded from model fitting and then predicted using the model identified from the remaining data, as shown in Fig. \ref{fig:mj_figure2} (b). The calibration accuracy was quantified using the correlation coefficient and root mean square error (RMSE). The cross-validated force estimates showed strong agreement with the ground-truth calibration measurements, with a correlation coefficient of 0.9994 and an RMSE of 1.94 N (correspondingly 1.14\%). The fitted calibration curve was also compared with the ground-truth measurements, confirming that the linear model accurately captured the voltage–force relationship within the tested force range.}  

\vspace{-2 mm}
\subsection{\textcolor{black}{Identification – CPR Voltage vs. Force Measurements}}

\textcolor{black}{The purpose of the identification is to dynamically model the CPR as a single-input/single-output system, where the input is the actuator voltage command and the output is the resulting waist-pull force measured by the calibrated load cell.}
\textcolor{black}{Specifically, a series of step-up voltage commands changing from 2.0 V to 7.5 V with an increment of 0.5 V were applied to the actuator for three repetitions, and the corresponding waist-pull force responses were recorded using the calibrated load cell. These step-response datasets were used in the MATLAB System Identification Toolbox to derive candidate transfer-function models.} By comparing the model-based output signal with the measured force for each step input, the best-fit transfer function model obtained had three poles and no zeros for each step input signal. Consequently, this format was applied uniformly to all transfer functions. The average of the corresponding coefficients across transfer functions derived from the repeated system’s step response was calculated, and the nominal transfer function was given as
\begin{equation}
\textcolor{black}{G_P(s)} = \frac{1480000}{{s}^3 + 75.472{s}^2 + 4212s + 127000}.
\label{eq: nominal transfer function}
\end{equation}

\textcolor{black}{To quantitatively validate the nominal CPR model, the recorded voltage command at each voltage level was applied to $G_P(s)$ in (\ref{eq: nominal transfer function}), and the predicted force response was compared with the corresponding measured force response. Across the applied series of step-voltage levels, the range-normalized root-mean-square error (NRMSE) was $2.76 \pm 0.85\%$ (mean $\pm$ sample standard deviation across voltage levels). The condition-specific RMSE, NRMSE, and Pearson correlation coefficients are reported in Supplementary Table~S1. Representative comparisons between the measured and model-predicted force responses are shown in Supplementary Figure~S1.}

The state space representation of the nominal dynamic model identified in (\ref{eq: nominal transfer function}) can be represented as

\begin{equation}  
\begin{aligned}
\dot{x} &= \begin{bmatrix}
0 & 1 & 0 \\
0 & 0 & 1 \\
-127000 & -4212 & -75.472
\end{bmatrix} x + \begin{bmatrix}
0 \\
0 \\
1480000
\end{bmatrix} u \\
y &= \begin{bmatrix}
1 & 0 & 0
\end{bmatrix} x,
\end{aligned}
\label{eq:state_space equation}
\end{equation}
where  $x = [x_1,\, x_2,\, x_3]^T = [f,\, \Dot{f},\, \Ddot{f}]^T$ are the state variables and $f, \, \Dot{f},\, \Ddot{f}$ denote the load cell's force measurement, first-order time derivative, and second-order time derivative.

\vspace{-2 mm}
\section{CONTROLLER DEVELOPMENT AND STABILITY ANALYSIS}

We model the system in (\ref{eq: nominal transfer function}) as 
\begin{equation}\label{eq:dynamics-uncertain-original}
\left\{ \begin{aligned}
  \dot x(t) &= Ax(t) + Bu(t)+w(t), \hfill \\
  y(t) &= Cx(t), \ x(0) = x_0, 
\end{aligned}\right.    
\end{equation}
\textcolor{black}{where $x(t)\in\mbR^n$, $u(t)\in \mbR^m$ and $y(t)\in\mbR^p$ are  the state, input and output vectors, respectively, $x_0\in\mbR^n$ is the initial state vector, $w(t)\in \mbR^n$ denotes the disturbance. In the current identified $3^{rd}$-order model, $n = 3, ~m = 1$, and $p = 1$.} 

\begin{figure}[t] 
    \centering
    \includegraphics[width= 0.98\linewidth]{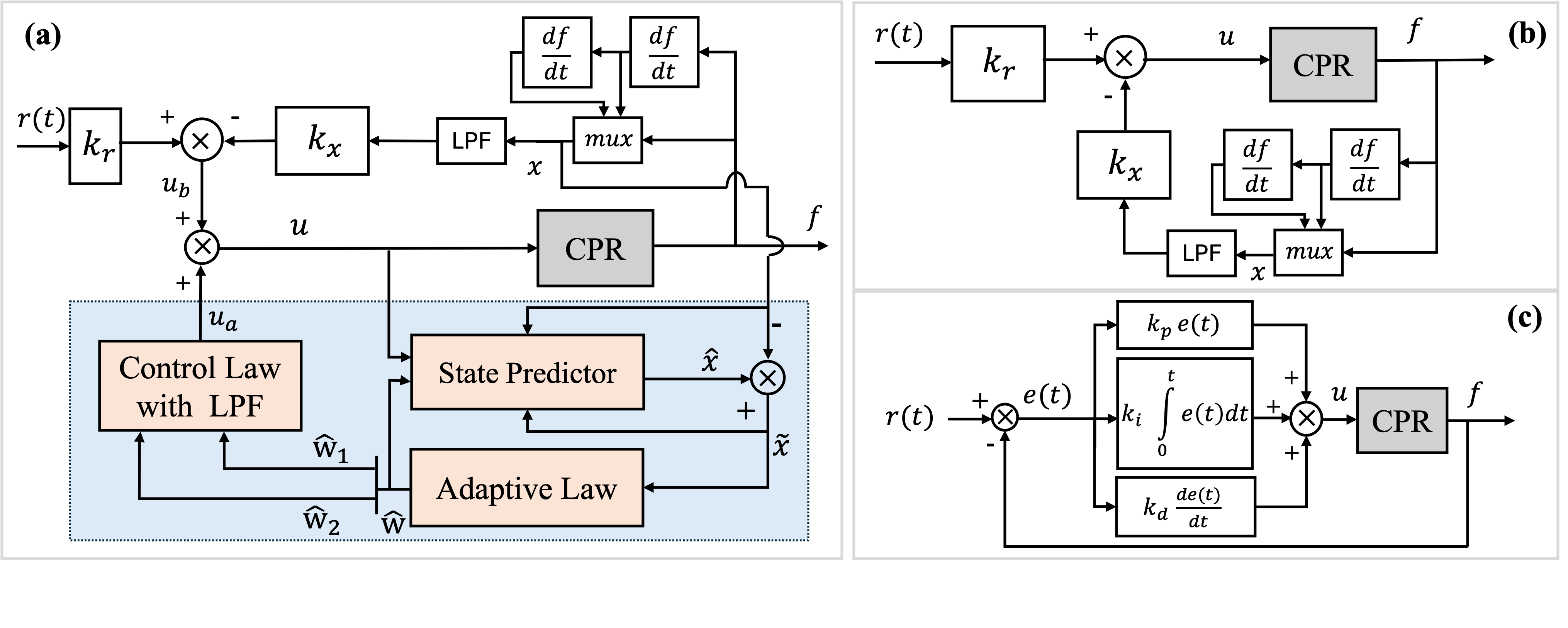}
    \vspace{-6 mm}
   \caption{\textcolor{black}{Demonstration of control block diagrams. (a) The framework of FSFRI control with $\mathcal{L}_1$ adaptive control (highlighted in blue) for the CPR, (b) FSFRI control block diagram, and (c) PID control block diagram.}}
    \label{fig:adaptive control framework}
\end{figure}

We adopt a compositional control law
\begin{equation}\label{eq:total-control-law}
    u(t)=u_\textup{b}(t) +u_\at(t),
\end{equation}
where $u_\textup{b}(t)$ is the baseline control input that achieves desired performance in the absence of the uncertainty $w(t)$, and
$u_\at(t)$ is the vector of the adaptive control inputs designed to mitigate the effect of the disturbance.  Fig. \ref{fig:adaptive control framework} illustrates the framework of \hl{FSFRI+$\mathcal{L}_1$AC}, FSFRI, and PID controllers, respectively. 

\vspace{-2 mm}
\subsection{ Baseline Controller} 
The baseline controller, $u_\textup{b}(t)$, is given by a state feedback-feedforward controller, called full state feedback control with reference input (FSFRI), as
\vspace{-1 mm}
\begin{equation}\label{eq:baseline-control-law}
   u_\textup{b}(t) = -K_xx(t) + K_r{r(t)}, 
\end{equation}
where $r(t)$ is the reference signal, and $K_x$ and $K_r$ are feedback and feedforward gains. 
For improved tracking performance in the presence of uncertainty, we leverage an \loneAC. 

When all state variables can be reliably measured, a full-state feedback control law without reference input, e.g., the first part in (\ref{eq:baseline-control-law}) can be implemented as
\vspace{-1 mm}
\begin{equation}
    u_{b1}(t) = -K_x{x(t)} = -[k_1,\, k_2,\, k_3][x_1,\,x_2,\,x_3]^T, 
    \label{eq:full-state-feedback}
\end{equation}
where $k_1$, $k_2$, and $k_3$ represent the feedback control gains. \textcolor{black}{Following the standard state-feedback pole-placement design, the desired closed-loop poles were selected as $p_0=-80+4i$, $p_1=-80-4i$, and $p_2=-80$, so the feedback control gain, $K_x$, could be calculated.   These poles were chosen to obtain a fast and well-damped force response for CPR operation, with the target step-response characteristics of less than 15\% overshoot, rise time below 0.05 s, and steady-state error below 10\% \cite{akinniyi2024development}. The large negative real components provide rapid convergence, while the small imaginary components produce a highly damped transient response. The feedforward gain, $K_r$, was then computed by enforcing unity DC gain from the reference force input to the measured force output, thereby reducing steady-state tracking error, as}
\vspace{-1 mm}
\begin{equation}
    K_r = -1/(CA_{cl}^{-1}B),
    \label{eq:feedforward gain}
\end{equation}
where \textcolor{black}{$A_{cl}= A-BK_x$}. Notice that the transfer function from $r$ to $y$ is $G(s)=C(sI-A_{cl})^{-1}BK_r$. By setting the DC gain of the transfer function, which is equal to $G(0)=-CA_{cl}^{-1}BK_r$ to 1, one can immediately get the above expression of $K_r$.

\textcolor{black}{The role of the \loneAC~differs from that of the feedforward term. The feedforward component improves tracking of the known reference trajectory under the nominal identified dynamics, whereas the \loneAC~compensates for bounded disturbances, unmodeled dynamics, end-effector compliance, and human-induced interaction variability.}

\vspace{-2 mm}
\subsection{\lonew  Adaptive Controller Design}\label{sec:L1AC}
Plugging the baseline controller \cref{eq:baseline-control-law} into \cref{eq:dynamics-uncertain-original} gives
\begin{equation}\label{eq:dynamics-uncertain}
\left\{ \begin{aligned}
  \dot x(t) &= A_mx(t) + BK_r r(t)+Bu_a(t)+w(t), \hfill \\
  y(t) &= Cx(t), \ x(0) = x_0, 
\end{aligned}\right.    
\end{equation}
where $A_m=A-BK_x$.

\loneAC~is a robust adaptive control technique that has been verified on many real-world systems 
 including aircraft \cite{naira2011L1_Safety-pz111,ackerman2017evaluation1,ackerman2019Learjet}, and robots \cite{wu2025L1quad1,hanover2021performance-mpc-quad}. A typical \loneAC~is  comprised of three elements, namely a state predictor, an adaptive law and a low-pass filtered control law. For the system \cref{eq:dynamics-uncertain}, the {\bf state predictor}  is defined by 
 \vspace{-1 mm}
\begin{multline}\label{eq:state-predictor}
\dot {\hat x} (t)= A_m x(t) + B K_r r(t) + B u_\at (t) + \hat w(t) +  A_e \tilx(t), \\ \hat x(0) = x_0 
\end{multline}
where $\tilx(t) = \hat x(t) - x(t)$ is the prediction error, $A_e$ is a Hurwitz matrix, 
$\hat w (t)$ 
is the estimate of $w(t)$. The estimate $\hat w(t)$ is updated by the following piecewise-constant {\bf adaptive law} (similar to that in \cite[Section~3.3]{naira2010l1book-pz}):
\begin{equation}\label{eq:adaptive_law}\left\{
\begin{aligned}
&  \hat w(t) &  &  \hspace{-4mm}=  
\hat w(iT)
    , \quad t\in [iT, (i+1)T), \\
& \hat w(iT) &
& \hspace{-4mm}= - \Phi^{-1}(T)e^{A_eT}\tilde{x}(iT),
\end{aligned}\right.
\end{equation}where $T$ is the estimation sampling time{, and $\Phi(T)\trieq A_e^{-1}\left(e^{A_eT}\!-I_n\right)$}. Set
\begin{equation}
    \begin{bmatrix}
        \hat w_1(t) \\
        \hat w_2(t) 
    \end{bmatrix}
    =[B \ {B_u}]^{-1} \hat w(t) = \begin{bmatrix}
        B^\dagger \\
        B_u^\dagger
    \end{bmatrix} \hat w(t),
\end{equation}
where ${B_u}\in\mbR^{n\times n-m}$ is a matrix with full column rank satisfying rank$[B\ {B_u}] =n$ and $B^T {B_u} = 0$. $B^\dagger$ and $B_u^\dagger$ denote the pseudo-inverse of $B$ and $B_u$, respectively. Here, $\hat w_1(t)$ and $\hat w_2(t)$ denote the matched and unmatched components of the disturbance, respectively. Finally, following \cite{naira2010l1book-pz}, we set the {\bf control law} (in the Laplace domain) as
\vspace{-1 mm}
\begin{equation}\label{eq:l1-control-law}
   u_\at(s) = -\mcC(s)\left(\hat w_1(s) + H_m^{-1}(s)H_{um}(s){\hat w_2(s)}\right),
   \vspace{-1 mm}
\end{equation}
where $\mcC(s)$ denotes a low-pass filter,  $\hat w_i(s)$ ($i=1,2$) denotes the Laplace transform of $\hat w_i(t)$,
\begin{subequations}
   \begin{align}
    H_m(s) = C(sI-A_m)^{-1}B, \\
    H_{um}(s) = C(sI-A_m)^{-1}{B_u}.
\end{align} 
\end{subequations}
Note that the control law \cref{eq:l1-control-law} tries to cancel the matched uncertainty and the effect of unmatched uncertainty on the outputs, within the bandwidth of the filter $\mcC(s)$. 

\vspace{-4 mm}
\subsection{\loneAC~ Stability and Performance Analysis}
For the state feedback case, stability and performance analysis for an \loneAC~has been well established for various systems subject to different uncertainties \cite{naira2010l1book-pz,lakshmanan2020safe,zhao2024robust}. In fact, this manuscript considers a linear system subject to matched and unmatched disturbances (that depend on time only), which can be seen as a special case of the scenarios considered in \cite[Section 3.3]{naira2010l1book-pz} and \cite{tao2024mpc-adaptive}. In particular, \cite[Section 3.3]{naira2010l1book-pz} considers unmodeled dynamics that can depend on time and hidden states, while \cite{tao2024mpc-adaptive} considers matched and unmatched nonlinear uncertainties that can depend on both time and states. 
As a result, stability and performance analysis can be easily established by adapting the results in  \cite[Section 3.3]{naira2010l1book-pz} and \cite{tao2024mpc-adaptive} when the states can be exactly measured. 

We present the stability and performance analysis of \loneAC~ under the assumption that we have access to the actual system states. In addition, we need the following assumption on the unknown disturbance. 
\vspace{-1 mm}
\begin{assumption}\label{assump:uncertainty-bnd}
The unknown disturbance $w(t)$ is bounded, i.e., there exists a positive constant $b_w$ such that 
    \begin{equation}\label{eq:w_bnd}
  \linfnorm{w} \leq b_w.
    \end{equation}
\end{assumption}

\noindent \textcolor{black}{For the following analysis, we introduce the definitions as}
\begin{align} 
 \mcH_{xm}(s) & \trieq \! (sI_n \!-\! A_m)^{-1}\! B,\label{eq:Hxm_defn}\\
 \mcH_{xu}(s) &\trieq\! (sI_n \!-\! A_m)^{-1} \!B_u, \label{eq:Hxu-defn}\\
  \mcH_{m}(s) & \trieq \! C(sI_n \!-\! A_m)^{-1}\! B,\label{eq:Hm_defn}\\
 \mcG_{xm}(s) & \trieq\! \mcH_{xm}(s)(I_m-\mcC(s)),
   \label{eq:Gm-defn} \\
\mcG_{xu}(s) &\trieq\! \left(I_n - \textcolor{black}{\mcH_{xm}(s)}\mcC(s)H_m^{-1}(s)C\right)\mcH_{xu}(s), \label{eq:Gxu-defn}\\
 \rho_\textup{in} &\trieq \lonenorm{s(sI_n-A_m)^{-1}}\max \infnorm{x_0}.  \label{eq:rho_in}
\end{align}
\textcolor{black}{Also, we define $\xin(t)$ as the state of 
    $\dot{x}_\textup{in}(t) = A_m \xin(t)$,  $\xin(0) = x_0,$
and we have $\xin(s) \trieq (sI_n-A_m)^{-1} x_0$.}

\textcolor{black}{We also define the following constants for future reference:}
\vspace{-2 mm}
\begin{subequations}\label{eq:alpha_012-gamma0-T-defn}
\begin{align}
    \textcolor{black}{\bar \alpha_0(T)}  \trieq& \textcolor{black}{\max_{t\in [0,T]}} \textcolor{black}{\int_0^t}{\textcolor{black}{\infnorm {e^{A_e(t-\tau)}}}} \textcolor{black}{d\tau},\label{eq:alpha_0-defn}\\
   \textcolor{black}{\bar \alpha_1(T)} \trieq& \textcolor{black}{\max_{t\in [0,T]}} \textcolor{black}{\infnorm{e^{A_e t}}},
   \label{eq:alpha_1-defn} \\
      \textcolor{black}{\bar \alpha_2(T)} \trieq& \textcolor{black}{\max_{t\in [0,T]}\int_0^t} \textcolor{black}{\infnorm{e^{A_e (t-\tau)}\Phi^{-1}(T)e^{A_eT}}}\textcolor{black}{d\tau},\label{eq:alpha_2-defn}
         \\
        \textcolor{black}{\gamma_0(T)} \trieq&  \left(\textcolor{black}{\bar \alpha_1(T)+\bar \alpha_2(T)+1} \right) \textcolor{black}{\bar\alpha_0(T) b_w}  \!\label{eq:gamma_0-T-defn} 
 \end{align}
\end{subequations}
\textcolor{black}{Based on the Taylor series expansion of $e^{A_eT}$, we have $\lim_{T\rightarrow 0} \int_0^T \infnorm{\Phi^{-1}(T)}d\tau$ is bounded, which further implies that $ \lim_{T\rightarrow 0} \bar \alpha_2(T)$ is bounded. Since $\lim_{T\rightarrow 0}\bar \alpha_0(T) =0 $, $\lim_{T\rightarrow 0}\bar \alpha_1(T)$ is bounded, and $b_w$ is bounded, we have}
\begin{equation}\label{eq:gammaT-to-0}
  \textcolor{black}{  \lim_{T\rightarrow 0} \gamma_0(T) = 0.}
\end{equation}


\textcolor{black}{Following the convention of an \loneAC \cite{naira2010l1book-pz}, 
we first introduce the following uncertainty-free nominal system}
 \begin{equation}\label{eq:dynamics-nominal}
\left\{ \begin{aligned}
\textcolor{black}{\dot x_\nt(t)} &\textcolor{black}{ = A_mx_\nt(t) + B K_r r(t), }\hfill \\
 \textcolor{black}{ y_\nt (t)} &\textcolor{black}{= Cx_\nt (t),} \ \textcolor{black}{x_\nt(0) = x_0.} 
\end{aligned}\right.    
\end{equation}
\textbf{}

\textcolor{black}{We then introduce the following reference system for performance analysis: }
\begin{subequations}\label{eq:ref-system}
  \begin{align}
  \hspace{-2mm} \textcolor{black}{\dot{x}_\rt(t)} &\! =\! \textcolor{black}{{A_m}x_\textup{r}(t) \!\!+ \!\! B K_r r(t) \!\!+\! \!B\left({u_{\textup{r}}}(t)\! \!+\!\!w_1(t)\right)\!\!+\!\!B_u w_2(t),} \label{eq:ref-system-x}  \\
  \hspace{-2mm} \textcolor{black}{{u_{\textup{r}}}(s)} & \! =\! \textcolor{black}{-\mcC(s)\left(w_1(s) + H_m^{-1}(s)H_{um}(s)w_2(s)\right),} \label{eq:ref-system-u} \\ 
  \hspace{-2mm} \textcolor{black}{{y_{\textup{r}}}(t)} & \! \textcolor{black}{=\! C x_\rt(t),}
  \end{align} 
\end{subequations}
\textcolor{black}{where $\xr(0)\! =\!x_0$, $w_1(s)$ and $w_2(s)$ denote the Laplace transforms of $w_1(t)$ and $w_2(t)$, respectively, and} 
\begin{equation}
    \begin{bmatrix}
        w_1(t) \\
        w_2(t)
    \end{bmatrix}
    = \begin{bmatrix}
        B^\dagger \\
        B_u^\dagger
    \end{bmatrix} w(t).
\end{equation}

\textcolor{black}{The control law in \eqref{eq:ref-system-u} depends on the true
uncertainties and is thus {\it not implementable}. The reference system is introduced to connect the adaptive closed-loop system with the nominal system and help characterize the performance of the adaptive closed-loop system.} \vspace{-1mm}
\begin{remark}
   \textcolor{black}{ When $\mcC(s)=1$ (corresponding to a low-pass filter with an infinitely high bandwidth, the control law in \cref{eq:ref-system-u} will completely cancel the matched uncertainty $w_1(t)$, and completely cancel the effect of $w_2(t)$ on the output channel. This can be easily verified by computing the Laplace transform of the output $y_\rt(t)$. In practice, the bandwidth of $\mcC(s)$ is limited for the sake of maintaining robustness of the adaptive closed-loop system \cite{naira2010l1book-pz}. The reference system represents the {best achievable} performance.} 
\end{remark}

\textcolor{black}{Lemma~1, Lemma~2, and Lemma~3 in Section~S1 of the Supplementary Material establish that both the states and inputs of the reference system \cref{eq:ref-system} are uniformly bounded.}

\begin{remark}
\textcolor{black}{Together with \cref{eq:gammaT-to-0}, Lemma~3 in Section~S1 of the Supplementary Material indicates that the differences between the states and adaptive inputs of the actual system \cref{eq:dynamics-uncertain} and those of the reference system \cref{eq:ref-system} can be made arbitrarily small by reducing the sample time $T$. In practice, the size of $T$ is limited by the computational hardware and measurement noise.}
\end{remark}

\vspace{-2 mm}
{\color{black}
\begin{remark}
    Regarding the proposed \loneAC, from a theoretical perspective, we present an \loneAC~ structure that incorporates unmatched uncertainty compensation for linear systems subject to both matched and unmatched external disturbances—an aspect that has not been previously studied. We also provide a formal analysis of stability and performance for the case of exact state measurement. While the controller structure and stability analysis can be viewed as a special case of existing work (e.g., \cite[Section 3.3]{naira2010l1book-pz}, which addresses unmodeled dynamics), we believe that explicitly detailing this controller structure and offering a more concise stability analysis for the external disturbance case is valuable. This contribution will benefit practitioners working on similar applications.
\end{remark}}

\vspace{-2 mm}
\section{Controller Evaluation}

\vspace{-0 mm}
\subsection{Force Tracking Performance in Simulation}

\textcolor{black}{The force tracking performance of \hl{FSFRI+$\mathcal{L}_1$AC} was compared with a robust $H_{\infty}$ controller, FSFRI, and a PID controller through simulations using a \textcolor{black}{periodic nonnegative half-sine tensile force reference} input (magnitude: 20 N, 40 N, 60 N, frequency: 0.5 Hz, duration: 8 s). The reference signals were selected as nonnegative periodic half-sine tensile force references, rather than zero-mean sinusoidal force commands, because the cable-driven pelvic robot can generate pulling force but cannot actively push through the cable. The simulations were conducted in a MATLAB-Simulink environment \textcolor{black}{with a control frequency of 500 Hz}, assuming that the external disturbance is bounded, thereby replicating system dynamics under typical operating conditions. To evaluate robustness, an additional bounded periodic half-sine disturbance with a force-equivalent amplitude of 50 N and frequency of 2 Hz was introduced into the simulation model. This disturbance with nonnegative values was not used as a physical CPR command; instead, it was implemented as a model-level external perturbation to mimic human-induced interaction disturbances. In the experimental tests, only nonnegative half-sine tensile force profiles were commanded to the CPR.}

\subsubsection{PID controller}
\textcolor{black}{\hl{In simulation,} PID gains were tuned and adjusted to be able to achieve a good force regulation performance for a step response with a magnitude of 40 N. The applied criteria for good force regulation include overshoot below 15\%, rise time below 0.05 s, and steady-state error below 10\%.} PID gains in simulation are set as $P$ = 0.01, $I$ = 1.2, and $D$ = 0.0001. 

\subsubsection{FSFRI controller}
\noindent The feedback gains in FSFRI  controller (\ref{eq:full-state-feedback}) were set as~ $K_x$ = \textcolor{black}{[0.2610 ~ 0.01014 ~ 0.0001112]}.

\subsubsection{$H_\infty$ controller}

An $H_\infty$ state-feedback controller with integral action was synthesized from a generalized plant using MATLAB's Robust Control Toolbox following standard robust-control procedures \cite{zhou1998essentials,skogestad2005multivariable}. The design yielded $\gamma=85.8617$, $\gamma_{\mathrm{cal}}=85.8580$, and $K_\infty=[0.4076~0.0193~0.0005~5.4716]$.

\subsubsection{\loneAC} The control parameters used for the \loneAC~ implementation in simulation and experiment were selected as:
\newline $T$ = 1~ms, $\hat{\omega}$ = 50~rad/s,
$A_e$ = {diag}([-10,-10,-10]).

\begin{figure}[t]
\centering
\includegraphics[width= 1\linewidth]{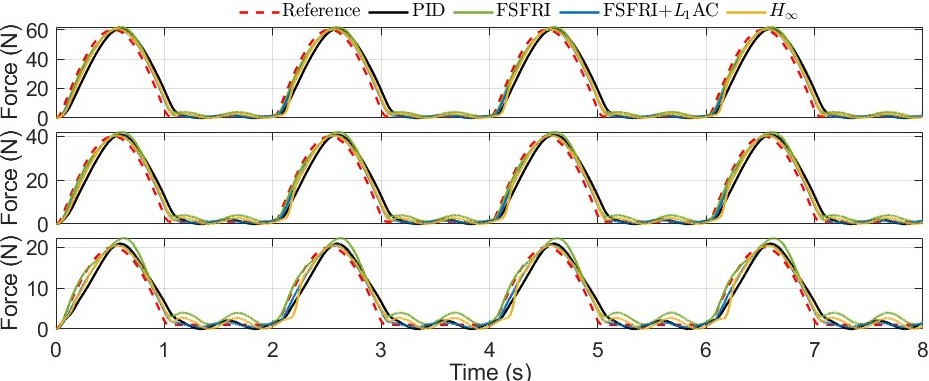}
\vspace{-6 mm}
\caption{Force trajectory tracking performance in simulation comparing PID, FSFRI, $H_\infty$, and FSFRI+\loneAC~controllers under 60~N (top), 40~N (middle), and 20~N (bottom) reference force inputs.
}
    \label{fig:simulation force tracking}
\end{figure}

\begin{table}[htp]
\caption{CONTROLLER PERFORMANCE RESULTS IN SIMULATION}
\vspace{-2 mm}
\textcolor{black}{Ref = Reference, NRMSE = Normalized RMSE, LT = Latency}
    \centering
     \small
    \begin{tabular}{c|cccc}
    \hline
Ref & Controller & RMSE (N) & \textcolor{black}{NRMSE (\%)}   & \textcolor{black}{LT (ms)}\\
         \hline
20 N & PID  & 2.29  & \textcolor{black}{11.5}  & \textcolor{black}{72}  \\
     &  FSFRI  & 2.40 & \textcolor{black}{12.0} & \textcolor{black}{36}   \\
     & \textcolor{black}{$H_\infty$} & \textcolor{black}{~1.39 }  & \textcolor{black}{~7.0 }  & \textcolor{black}{39}   \\
    &FSFRI + \loneAC  &1.17 & \textcolor{black}{5.9}  & \textcolor{black}{35} \\
      \hline
 40 N & PID  &4.33 & \textcolor{black}{10.8} & \textcolor{black}{72}   \\
     &  FSFRI  & 3.00 & \textcolor{black}{7.5}   & \textcolor{black}{37}   \\
     & \textcolor{black}{$H_\infty$} & \textcolor{black}{2.40} & \textcolor{black}{6.0} & \textcolor{black}{38}    \\
    &FSFRI + \loneAC  &2.30 & \textcolor{black}{5.8}  & \textcolor{black}{37} \\
     
  \hline

60 N & PID  &6.43 & \textcolor{black}{10.7}  & \textcolor{black}{71}   \\
     &  FSFRI  & 3.86  & \textcolor{black}{6.4}   & \textcolor{black}{30}\\
     & \textcolor{black}{$H_\infty$} & \textcolor{black}{3.51}  & \textcolor{black}{5.9} &  \textcolor{black}{38}   \\
    &FSFRI + \loneAC  &3.43  & \textcolor{black}{5.7}  & \textcolor{black}{37}  \\

\hline
\end{tabular}
\label{tab:simulation_table}
\end{table}

\subsubsection{Simulation results}
Fig.~\ref{fig:simulation force tracking} and Table~\ref{tab:simulation_table} show that FSFRI+\loneAC~achieved the lowest RMSE at all tested force magnitudes, demonstrating improved tracking accuracy and robustness under the modeled disturbance.

\vspace{-3 mm}
\subsection{Force Tracking Performance in Static Experiments}

\begin{figure}[t!]
    \centering
    \includegraphics[width= 0.98\linewidth]{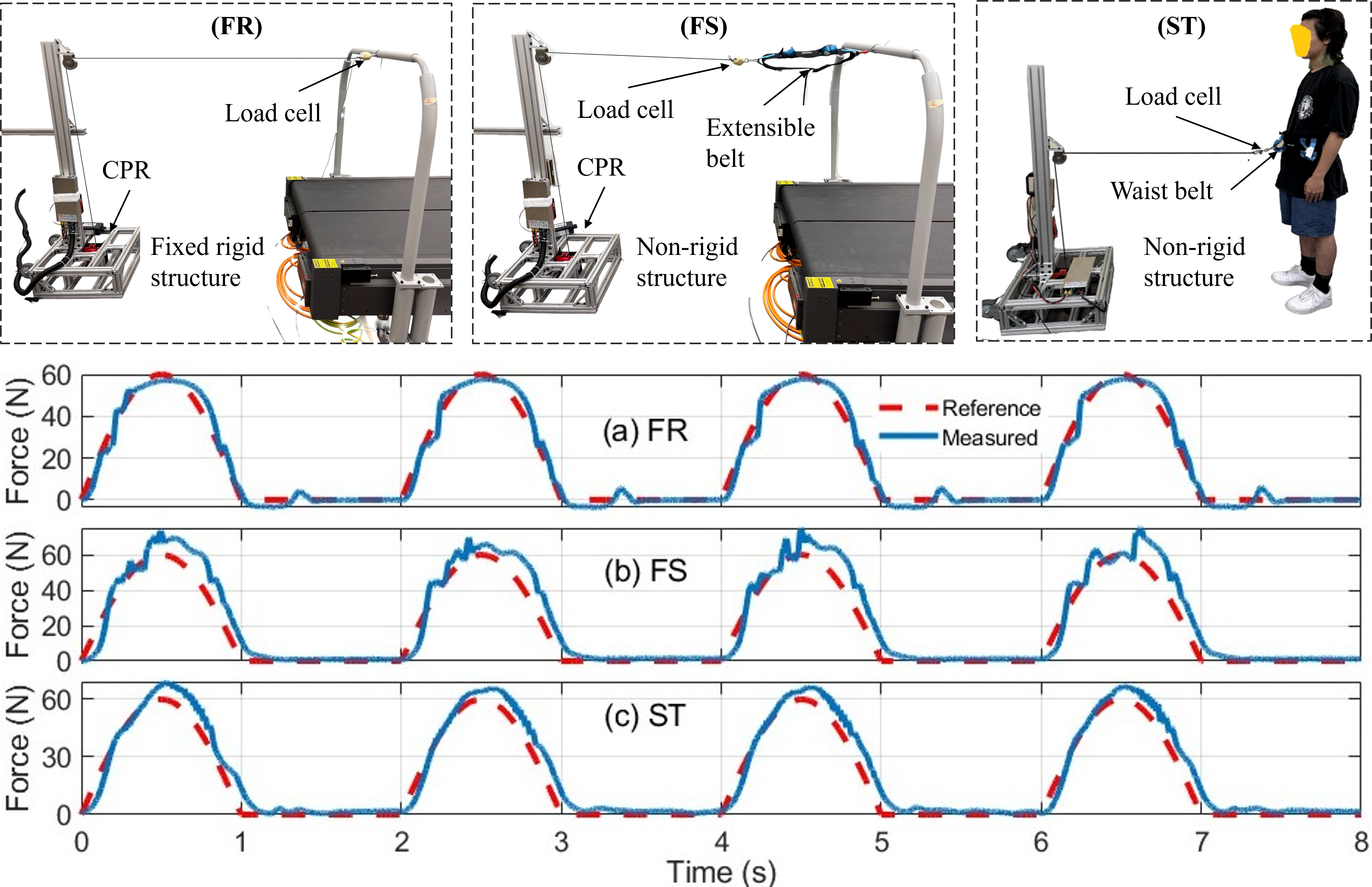}
    \vspace{-4 mm}
    \caption{\textcolor{black}{Static experimental setup (top panel) and results (bottom panel). Plots show FSF\textcolor{black}{RI} + \loneAC~ force trajectory tracking performance during (a) Fixed rigid object (FR) perturbation, (b) Fixed semi-rigid object (FS) perturbation, and (c) Human standing (ST) perturbation.}}   
    \label{fig:static experiment}
\end{figure}

The performance of \hl{FSFRI+$\mathcal{L}_1$AC} was evaluated and compared with FSFRI and $H_\infty$ controllers using \textcolor{black}{three static configurations, as shown in top subfigures in Fig. \ref{fig:static experiment}, fixed rigid object (FR), fixed semi-rigid object (FS), and human subjects standing (ST). Five perturbations were applied per trial for all conditions. Reference and measured forces were recorded during each trial to evaluate controller performance. }

\subsubsection{Fixed rigid object (FR)}

The CPR was secured to a wall, and its end-effector was attached to a rigid object positioned approximately 1.5~m from the robot. A \textcolor{black}{periodic nonnegative half-sine tensile force reference} force (60~N, 0.5~Hz) was generated in MATLAB-Simulink and translated into actuator voltage commands. The resulting pull-force was measured by the load cell placed between the end-effector and the load. To mitigate noise amplification arising from numerical differentiation of the measured force signal, low-pass filters were applied to the first and second derivatives of the load-cell measurements.

\subsubsection{Fixed semi-rigid object (FS)}
The experiment was repeated using a semi-rigid setup, in which an extensible belt connected the load cell to the rigid object. This configuration introduced compliance at the end-effector, enabling evaluation of controller performance under increased system flexibility.

\subsubsection{Human standing (ST)}
To assess performance under human interaction, the developed controller was tested with \textcolor{black}{10 young} healthy subjects \textcolor{black}{(age: 24.2 $\pm$ 3.2 years old, mass: 75.5 $\pm$ 10.7~kg)} in a standing posture. All human subjects provided informed consent, and the protocol was approved by the University of Alabama Institutional Review Board (\#21-06-4695-R2). 
Subjects were instructed to respond naturally without resisting the applied force.

\begin{table}[h]
\caption{Controller Performance Results in Experiment}
\vspace{-2 mm}
\noindent Magnitude: 60 N, FR = Fixed rigid object, 
FS = Fixed semi-rigid object, ST = Standing Perturbations, 
\textcolor{black}{LT = Latency}
\centering
\scriptsize
\begin{tabular}{c|cccc}
\hline
Config. & Controller & RMSE (N) & NRMSE (\%) & \textcolor{black}{LT (ms)}\\
\hline

FR & FSFRI
& 7.55 $\pm$ 0.33
& 12.58 $\pm$ 0.55
& \textcolor{black}{40.2 $\pm$ 1.5}\\

& \textcolor{black}{$H_{\infty}$}
& \textcolor{black}{6.83 $\pm$ 0.11}
& \textcolor{black}{11.38 $\pm$ 0.18}
& \textcolor{black}{42.0 $\pm$ 1.0}\\

& FSFRI + \loneAC
& 6.20 $\pm$ 0.26
& 10.33 $\pm$ 0.43
& \textcolor{black}{40.5 $\pm$ 2.0}\\

\hline

FS & FSFRI
& 9.80 $\pm$ 0.10
& 16.33 $\pm$ 0.17
& \textcolor{black}{44.4 $\pm$ 1.0}\\

& \textcolor{black}{$H_{\infty}$}
& \textcolor{black}{8.38 $\pm$ 0.16}
& \textcolor{black}{13.97 $\pm$ 0.26}
& \textcolor{black}{41.5 $\pm$ 1.5}\\

& FSFRI + \loneAC
& 7.58 $\pm$ 0.07
& 12.63 $\pm$ 0.12
& \textcolor{black}{42.0 $\pm$ 0.5}\\

\hline

ST & FSFRI
& \textcolor{black}{6.48 $\pm$ 0.74}
& \textcolor{black}{10.80 $\pm$ 1.23}
& \textcolor{black}{40.4 $\pm$ 5.0}\\

& \textcolor{black}{$H_{\infty}$}
& \textcolor{black}{5.88 $\pm$ 0.66}
& \textcolor{black}{9.80 $\pm$ 1.10}
& \textcolor{black}{38.4 $\pm$ 3.2}\\

& FSFRI + \loneAC
& \textcolor{black}{5.45 $\pm$ 0.67}
& \textcolor{black}{9.09 $\pm$ 1.12}
& \textcolor{black}{37.4 $\pm$ 4.5}\\

\hline
\end{tabular}
\label{tab:static_tale}
\end{table}

\begin{figure}[t!]
    \centering
\includegraphics[width=0.9\linewidth]{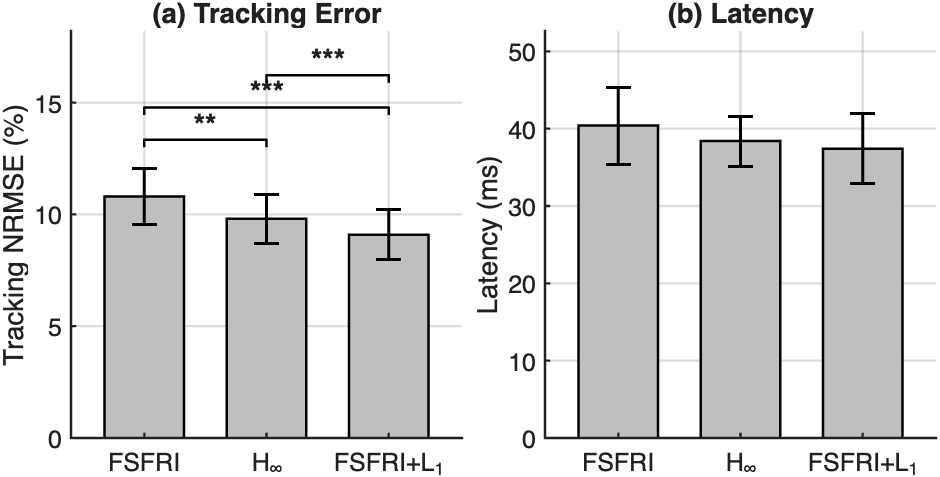}
\vspace{-0 mm}
    \caption{\textcolor{black}{Inter-subject force tracking performance comparison during static standing experiments using three controllers: FSFRI, $H_{\infty}$, and FSFRI + \loneAC. The presented bars and error bars represent mean and SD values across all 10 subjects. Paired t-tests with Holm-Bonferroni correction were performed between every pair of controllers. Significant differences are denoted as $*~p < 0.05$, $**~p < 0.01$, and $***~p < 0.001$. }}
    \label{fig:Statistics_standing}
\end{figure}

\textcolor{black}{In the static experimental evaluation, Fig. }\ref{fig:static experiment} (bottom) shows the \textcolor{black}{representative} force tracking performance of \hl{FSFRI+$\mathcal{L}_1$AC} during static experimental scenarios. In Table \ref{tab:static_tale}, \textcolor{black}{the force tracking performance parameters, including absolute RMSE, NRMSE, and latency, are calculated as mean and standard deviation (SD) values across trials under the FR and FS conditions, as well as across trials and subjects under the ST condition}. \textcolor{black}{For each force trajectory, LT was defined as the time
lag corresponding to the peak of the normalized cross-correlation
between the reference and measured force trajectories. Thus, LT
represents a cross-correlation-based delay estimate rather than an
average latency.} \textcolor{black}{Fig. \ref{fig:Statistics_standing} compares the performance of the three controllers under the static-standing condition across 10 subjects. In Fig. \ref{fig:Statistics_standing}(a), tracking error, quantified by NRMSE, progressively decreased from FSFRI to $H_\infty$ and FSFRI+\loneAC, with FSFRI+\loneAC{} achieving the lowest error. The mean tracking NRMSE values were 10.80$\pm$1.23\% for FSF\textcolor{black}{RI}, 9.80$\pm$1.10\% for $H_\infty$, and 9.09$\pm$1.12\% for FSFRI+\loneAC. Repeated-measures ANOVA showed a significant controller effect ($p < 0.001$), and Holm-corrected pairwise comparisons indicated significant differences between controllers. In Fig. \ref{fig:Statistics_standing}(b), although the overall controller effect for latency was significant ($p = 0.034$), the Holm-corrected pairwise comparisons did not show any significant differences between any controller pairs. Notably, \hl{FSFRI+$\mathcal{L}_1$AC} demonstrated improved force-tracking \hl{accuracy} under the three examined static conditions, when compared with both FSFRI and $H_\infty$ controllers.} \hl{Effect sizes and confidence intervals are reported in Supplementary Tables S2 and S3.}

\vspace{-3 mm}
\section{\textcolor{black}{\protect\hl{Gait-Cadence-Based} Perturbation Experimental Results and Discussions}}

\subsection{\textcolor{black}{Walking Setup and Protocol}} 
\begin{figure} [htp]
     \includegraphics[width= 1\linewidth]{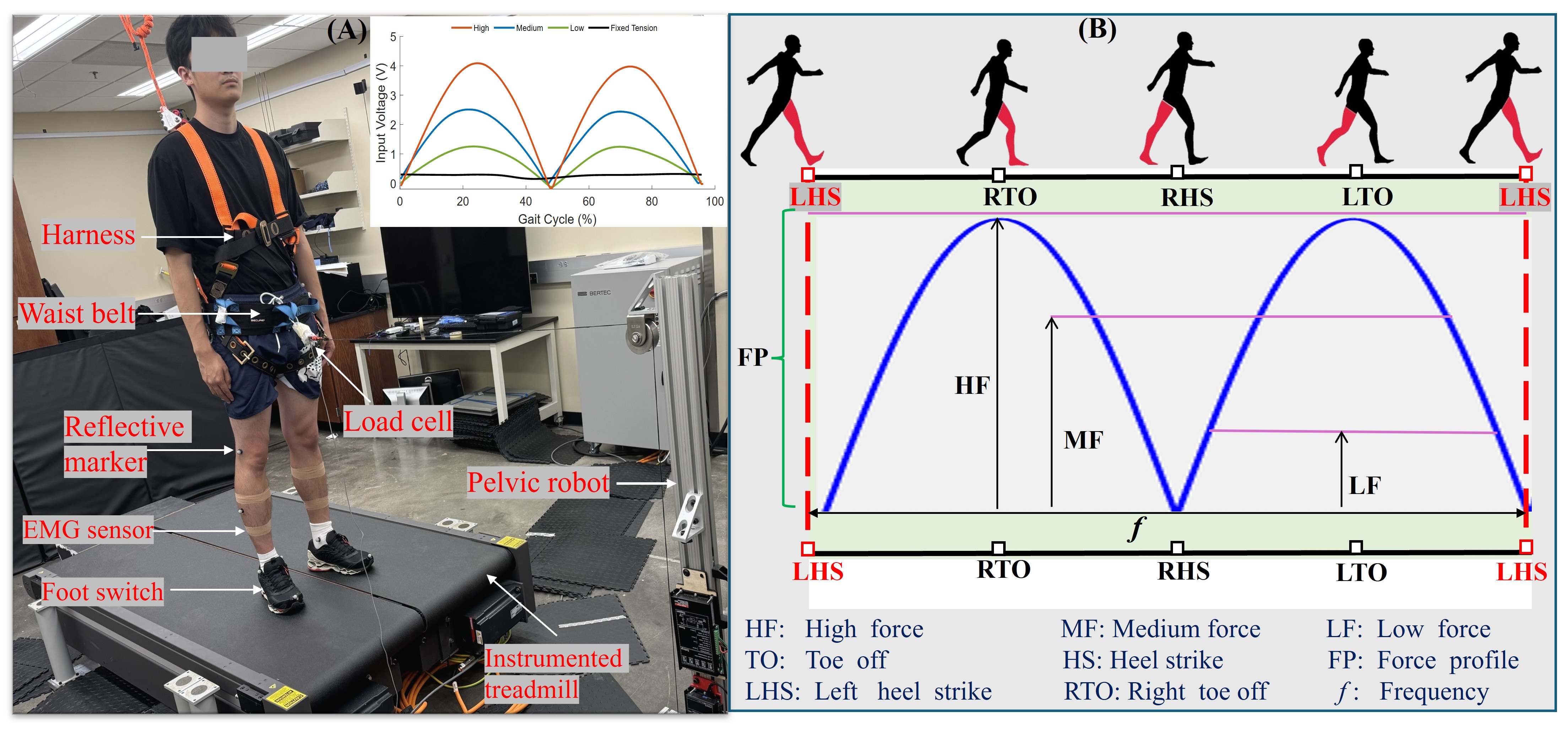}
     \vspace{-8 mm}
   \caption{\textcolor{black}{\protect\hl{Walking protocol with gait-cadence-based perturbations.} (A) The experimental setup with a safety harness, sensors, and a waist belt with an attachment to the CPR.} (B) \protect\hl{Schematic of the gait-cadence-based waist-pull force profile.} The amplitude is determined by the subject’s \% BW.}
    \label{fig:experimental setup}
\end{figure}

\textcolor{black}{The same 10 young healthy} subjects participated in \textcolor{black}{\hl{two walking experimental sessions},} \textcolor{black}{with each session including five conditions:} free walking, walking with fixed tension, walking with low force perturbation, walking with medium force perturbation, and walking with high force perturbation. \textcolor{black}{In these two walking experimental sessions, FSFRI and FSFRI+\loneAC~ were applied separately for subsequent analysis.} \hl{The order of the two controller sessions, FSFRI and FSFRI+$\mathcal{L}_1$AC, was randomized across subjects to reduce systematic controller-order effects. The interval between the two sessions was at least 10 minutes to reduce potential fatigue or short-term adaptation. Within each controller session, the five walking conditions were performed in a fixed progressive order from lower to higher perturbation intensity for participant safety and tolerance.} In each condition, subjects walked on an instrumented treadmill (Bertec Corp., Columbus, OH, USA) for 6 minutes at a constant speed of 1.0 m/s. Each subject wore a waist belt with an attachment point for the cable, and the CPR's cable was attached to the waist belt at the anterior position to apply the desired force profile to the pelvis (Fig. \ref{fig:experimental setup}(A)). For safety, subjects wore a harness attached to the ceiling during the experiments, and both subjects and the experimenter had stop switches to stop the CPR and treadmill in case of device malfunction. \textcolor{black}{The ground reaction force measurements from the force plates with a threshold of 20 N} were used for detecting heel strike and toe-off events \textcolor{black}{on both legs}, thereby measuring consecutive gait cycles. The time for each gait cycle is calculated and averaged over the duration of 5 gait cycles. A MATLAB Simulink model calculates the subject’s average step frequency every 5 gait cycles and updates the \loneAC~ code block with the calculated value. The controller then applies \hl{two gait-cadence-based nonnegative periodic half-sine force profiles} in Fig. \ref{fig:experimental setup}(B), which serve as a perturbation to the subject based on the measured step frequency and specified magnitude.  \hl{The force-profile frequency is based on the measured cadence}, with the peak amplitude normalized to a percentage of the subject's body weight (BW). \hl{This structured loading pattern provides smooth and bounded force transitions and minimizes disruption to natural gait dynamics} \cite{perry2024gait}. \textcolor{black}{The walking experimental setup and demonstration could be found in the supplementary video.}

During the free walking condition, each subject walks on the treadmill without a perturbation. For the fixed tension condition, a constant waist-pull perturbation force of 3 N was applied to the subject consistently while walking. \hl{Gait-cadence-based perturbations} with the peak magnitudes of 2\% BW, 4\% BW, and 6\% BW were applied as the low-force, medium-force, and high-force walking conditions, respectively. \textcolor{black}{A 5-minute rest period was provided to all subjects after each walking condition to prevent muscle fatigue.}

\vspace{-3 mm}
\subsection{\textcolor{black}{Force Tracking Performance in Walking Experiments}}

\begin{figure}[htp]
    \centering
    \includegraphics[width=1\linewidth]{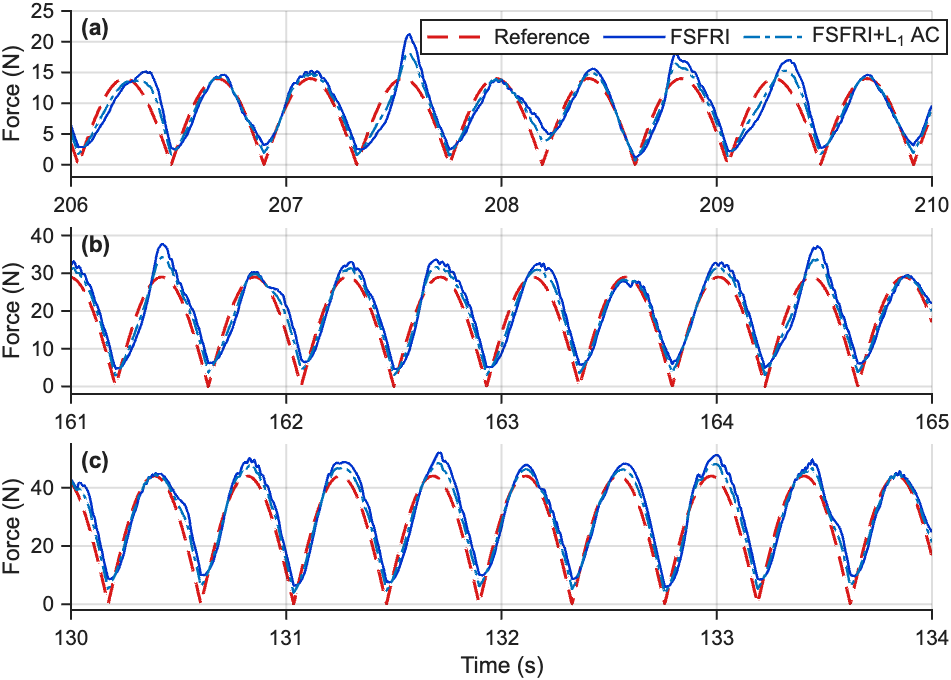}
    \vspace{-8 mm}
    \caption{\textcolor{black}{Perturbation force trajectory tracking control performance during treadmill walking experiments by using FSFRI and FSFRI+\loneAC~ controllers. (a) Low-force magnitude of 2\% BW, (b) medium-force magnitude of 4\% BW, and (c) high-force magnitude of 6\% BW.}}
    \label{fig:controller_comparison_walking}
\end{figure}

\textcolor{black}{To validate the force control performance during the dynamic walking condition, both FSFRI and FSFRI+\loneAC~ controllers were applied and compared. The example force measurements and reference signals from an arbitrarily selected 4-second window on one subject are shown in Fig. \ref{fig:controller_comparison_walking}, where the force-tracking performance of the FSFRI controller and FSFRI+\loneAC~ controller was compared under three representative force conditions. Across all three conditions, both controllers generally followed the reference force profiles, demonstrating stable tracking behavior over repeated cycles. However, the FSFRI controller showed noticeable peak overshoot and larger deviations from the reference, particularly during higher-force transitions and near several peak force regions. In comparison, the FSFRI+\loneAC~ controller produced responses that more closely followed the reference trajectory with reduced overshoot and improved tracking consistency across the tested force ranges. These representative results indicate that incorporating $\mathcal{L}_1$ adaptive compensation improved the transient tracking behavior and enhanced robustness of force regulation during repeated perturbation delivery.}

\vspace{-2 mm}

\begin{figure}[htp]
    \centering
    \includegraphics[width=1\linewidth]{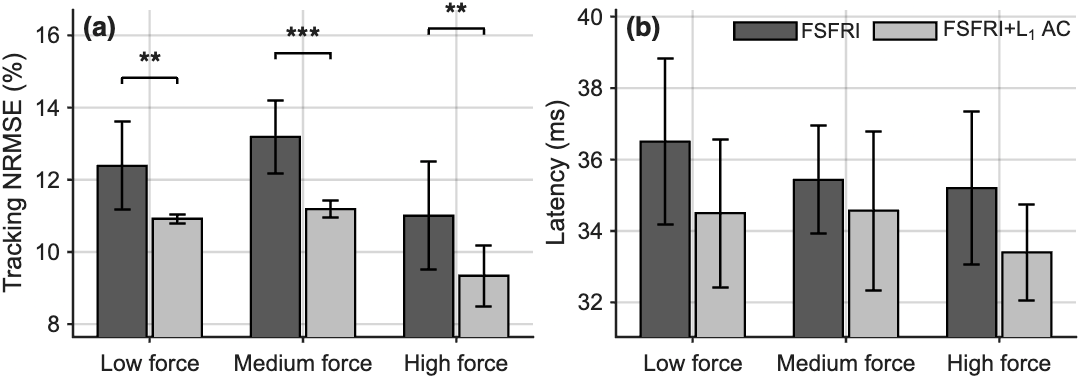}
    \vspace{-7 mm}
\caption{\textcolor{black}{Statistical comparison of controller performance during walking experiments under low-, medium-, and high-force perturbation conditions. (a) Tracking NRMSE and (b) latency are compared between the FSFRI and FSFRI+\loneAC~ controllers. \protect\hl{For each controller and force condition, each subject contributed one NRMSE and one latency value calculated from the complete 6-min trial.} \protect\hl{Bars and error bars denote mean and SD across 10 subjects.} \protect\hl{Paired t-tests were performed within each force condition, with Holm-Bonferroni correction across the three conditions.}}}
    \label{fig:controller_statistics_walking}
\end{figure}

\textcolor{black}{Across all 10 human subjects, the force tracking control performance comparison is summarized in Fig. \ref{fig:controller_statistics_walking}, which demonstrated that the FSFRI+\loneAC~ controller significantly reduced tracking NRMSE compared with the FSFRI controller across all three perturbation force conditions. Under the low-force condition, tracking NRMSE decreased from 12.39 ± 1.22\% to 10.92 ± 0.13\% \hl{($p = 0.003$)}. Under the medium-force condition, NRMSE decreased from 13.19 ± 1.01\% to 11.19 ± 0.22\% \hl{($p < 0.001$)}. Under the high-force condition, NRMSE decreased from 11.00 ± 1.49\% to 9.34 ± 0.84\% \hl{($p = 0.003$)}. Overall, the NRMSE reduction is 14.0\% by using the proposed controller. In contrast, although the FSFRI+\loneAC~ controller showed slightly lower mean latency than the FSFRI controller across all force perturbation conditions, the differences were not statistically significant: low force, 36.5 ± 2.3 ms versus 34.5 ± 2.1 ms \hl{($p = 0.188$)}; medium force, 35.4 ± 1.5 ms versus 34.5 ± 2.2 ms \hl{($p = 0.188$)}; and high force, 35.2 ± 2.2 ms versus 33.4 ± 1.4 ms ($p = 0.056$). These results indicate that the $\mathcal{L}_1$ adaptive compensation primarily improved tracking accuracy, while latency showed a decreasing trend without reaching statistical significance.}

\vspace{-2 mm}

\vspace{-3mm}
\subsection{\textcolor{black}{Biomechanical Results and Analysis}}
\begin{figure}[h]
  \includegraphics[width= 1\linewidth]{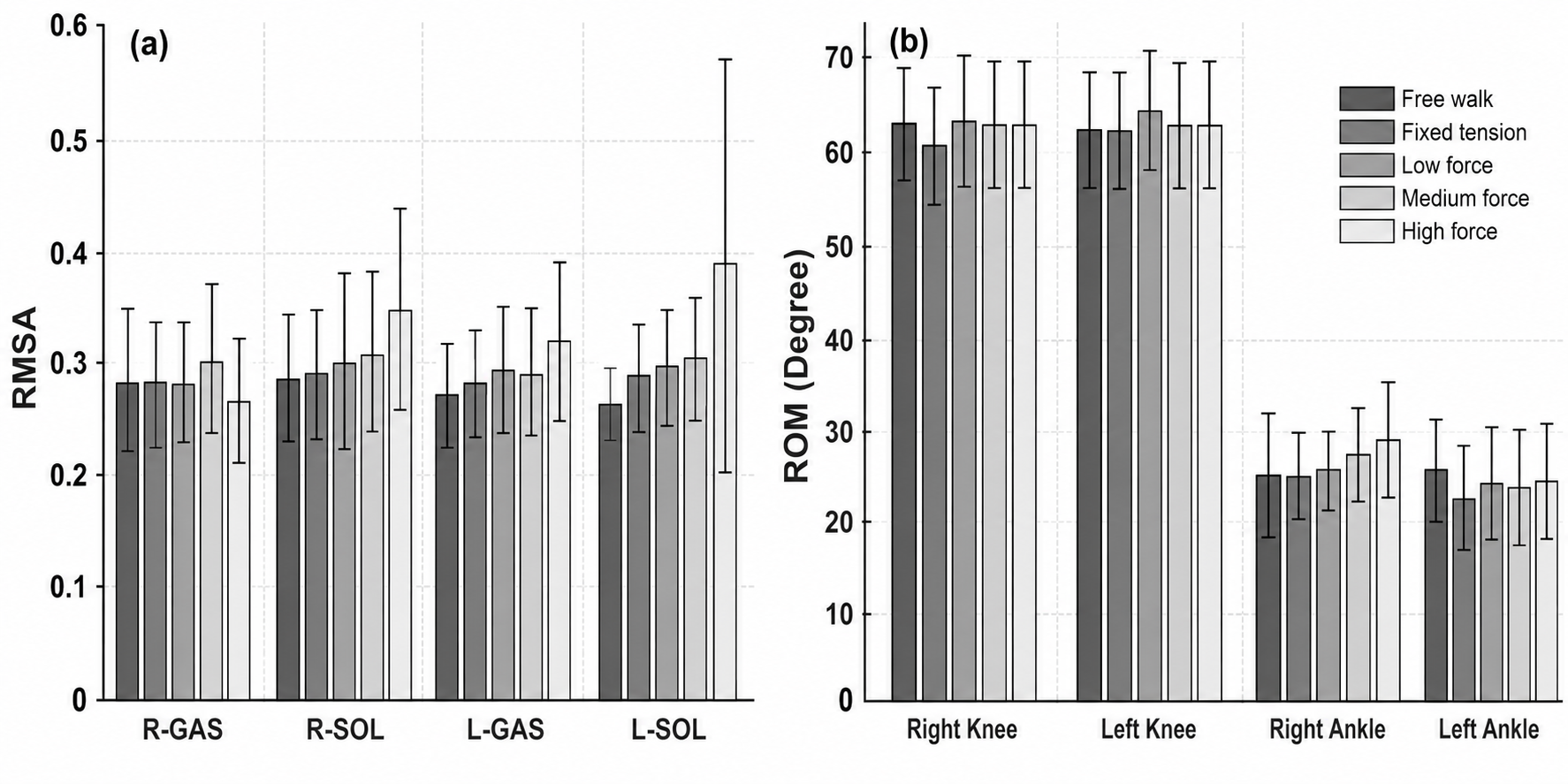}
  \vspace{-9 mm}
     \caption{\textcolor{black}{Normalized RMSA results of calf muscles and dynamic ROM results of knee and ankle joints across all subjects under the walking conditions. (a) RMSA of the right and left medial gastrocnemius (R-GAS, L-GAS) and soleus (R-SOL, L-SOL) muscles averaged over forty gait cycles; (b) right and left knee and ankle joint ROM values averaged over forty gait cycles, with bars and errors representing mean and SD values across subjects.}}
    \label{fig:RMSA_ROM}
\end{figure}

The muscle activity of the medial gastrocnemius (GAS) and lateral soleus (SOL) muscles of the lower limb was collected bilaterally using wireless surface electromyographic (sEMG) sensors (Delsys Inc. MA, USA) at 1000 Hz. The raw EMG signals were bandpass filtered (20–400 Hz), full-wave rectified, and low-pass filtered at 6 Hz to obtain linear envelopes. The processed signals were then normalized to maximum voluntary isometric contraction values, and the root mean square average (RMSA) was computed for each gait cycle. Fifteen retroreflective markers placed on the anatomical joints of the subjects' lower-limb were used to collect motion capture data (VICON, UK) at 100 Hz, which were used to calculate knee and ankle joint angles. The sEMG and motion-capture data were recorded during the second 3-minute walking period under each walking condition. A one-way \textcolor{black}{repeated-measures} ANOVA statistical test was performed on the processed \textcolor{black}{sEMG data and joint motion data} to determine the effect of waist-pull perturbations during walking. \textcolor{black}{Fig.~\ref{fig:RMSA_ROM} and Table~\ref{tab:gait_parameters} report biomechanical outcomes from the walking session using the FSFRI+\loneAC~controller.}

\textcolor{black}{The normalized RMSA values of the bilateral GAS and SOL muscles were evaluated across 40 gait cycles during the second 3-minute walking period under the free-walk, fixed-tension, low-force, medium-force, and high-force conditions, as summarized in Fig.~\ref{fig:RMSA_ROM}(a). Across the five walking conditions, the RMSA values remained within a comparable range for both legs and muscle groups, although a modest increase in SOL activation was visually observed under the high-force condition. A one-way repeated-measures ANOVA detected no statistically significant condition effect on GAS or SOL RMSA within the tested cohort and perturbation range.}

\begin{table}[t]
\centering
\caption{Step time and step length across all subjects under different perturbed walking conditions.}
\vspace{-2 mm}
\label{tab:gait_parameters}
\begin{tabular}{lcccc}
\toprule
\textcolor{black}{
\multirow{2}{*}{Gait parameters/conditions}}
& \multicolumn{2}{c}{\textcolor{black}{Step time (s)}}
& \multicolumn{2}{c}{\textcolor{black}{Step length (mm)}} \\
\cmidrule(lr){2-3} \cmidrule(lr){4-5}
& \textcolor{black}{Mean} & \textcolor{black}{SD} & \textcolor{black}{Mean} & \textcolor{black}{SD} \\
\midrule
\textcolor{black}{Free walking}                  & \textcolor{black}{0.592} & \textcolor{black}{0.016} & \textcolor{black}{568.9} & \textcolor{black}{11.8} \\
\textcolor{black}{Fixed tension walking}          & \textcolor{black}{0.588} & \textcolor{black}{0.019} & \textcolor{black}{566.3} & \textcolor{black}{23.7} \\
\textcolor{black}{Low-force perturbed walking}    & \textcolor{black}{0.581} & \textcolor{black}{0.018} & \textcolor{black}{555.9} & \textcolor{black}{20.2} \\
\textcolor{black}{Medium-force perturbed walking} & \textcolor{black}{0.562} & \textcolor{black}{0.019} & \textcolor{black}{537.1} & \textcolor{black}{26.3} \\
\textcolor{black}{High-force perturbed walking}   & \textcolor{black}{0.556} & \textcolor{black}{0.020} & \textcolor{black}{528.6} & \textcolor{black}{42.1} \\
\bottomrule
\end{tabular}
\vspace{-2 mm}
\end{table}

\textcolor{black}{The dynamic range of motion (ROM) results of knee and ankle joints in the sagittal plane across all subjects under different perturbed walking conditions are presented in Fig.~\ref{fig:RMSA_ROM}(b). Overall, the ROM values on either knee or ankle joint remained within a comparable range, although a modest increase in right ankle ROM was visually observed under the low-force, medium-force, and high-force conditions. A one-way repeated-measures ANOVA showed no significant effect of perturbation condition on either knee or ankle ROM values.} 

\textcolor{black}{Additionally, Table~\ref{tab:gait_parameters} summarizes the step time and step length of the 10 subjects during five perturbed walking conditions. Overall, both spatiotemporal gait metrics exhibited condition-dependent modulation as the applied force level increased. The group-averaged step time was 0.592~$\pm$~0.016~s during free walking and remained similar during fixed-tension and low-force walking, with values of 0.588~$\pm$~0.019~s and 0.581~$\pm$~0.018~s, respectively. Step time further decreased under the medium- and high-force conditions to 0.562~$\pm$~0.019~s and 0.556~$\pm$~0.020~s, respectively. A repeated-measures ANOVA revealed a significant effect of walking condition on step time ($p=0.001$). Post-hoc paired comparisons with Holm-Bonferroni correction showed that step time was significantly longer in the low-force condition than in the medium-force condition ($p=0.042$) and in the high-force condition ($p=0.023$). Step length showed a comparable decreasing trend, changing from 568.9~$\pm$~11.8~mm during free walking and 566.3~$\pm$~23.7~mm during fixed-tension walking to 555.9~$\pm$~20.2~mm, 537.1~$\pm$~26.3~mm, and 528.6~$\pm$~42.1~mm under the low-, medium-, and high-force conditions, respectively. \hl{Step length showed a significant overall condition effect ($p=0.005$) and a descriptive decrease in the group means with increasing force, while no individual pairwise contrast remained significant after Holm-Bonferroni correction.}}

\vspace{-2 mm}
\subsection{\textcolor{black}{Discussions}}
\textcolor{black}{This study presents an \loneAC~for an end-effector-based CPR aimed at improving force tracking performance and minimizing the impact of external disturbances at the end effector. The controller was first evaluated in simulation and subsequently validated through experiments involving a rigid object and human subjects during standing tasks. \hl{In comparison with PID, FSFRI, and $H_{\infty}$ controllers, FSFRI+$\mathcal{L}_1$AC exhibited improved force-tracking accuracy in simulation. Consistent improvements were also observed in FR, FS, and ST scenarios, where FSFRI+$\mathcal{L}_1$AC demonstrated improved force-tracking accuracy relative to FSFRI and $H_{\infty}$.} Additionally, results from dynamic walking experiments on 10 human subjects demonstrated improved force-tracking accuracy with FSFRI+\loneAC~relative to the matched FSFRI baseline.} In contrast to existing cable-driven pelvic systems that primarily rely on PID-based control with supervisory strategies \cite{bhat2019analysis,vashista2014active,tan2020bump,chen2019design,gonabadi2020system}, the proposed system integrates an adaptive control framework capable of compensating for subject-induced and time-varying disturbances at the end-effector in real time. This capability improves robustness to disturbances under unpredictable human–robot interaction conditions during perturbation-based rehabilitation training.

\textcolor{black}{Although cross-device comparisons are limited by differences in actuation design, force waveform, perturbation magnitude, and testing protocol, published results provide useful context for the present CPR. Expressed relative to BW, the FSFRI+\loneAC~controller yielded walking RMSE values of 0.22\%, 0.45\%, and 0.56\% BW under the 2\%, 4\%, and 6\% BW conditions, respectively. These values are similar in magnitude to the 1.21\% BW within-step RMSE reported by Gonabadi et al. for cyclic waist assistance \cite{gonabadi2020system}. The same CPR platform achieved 0--90\% rise times of 29--32 ms under 20--80 N force-step inputs \cite{akinniyi2024development}. Bump'em reported closed-loop rise times of $44\pm0.7$ ms for 200 N standing perturbations and $41\pm2.7$ ms for 150 N walking perturbations \cite{tan2020bump}. Despite differences in force magnitude and experimental conditions, both systems exhibited rise times within tens of milliseconds. Overall, the proposed CPR achieves force-tracking accuracy and response speed comparable to representative cable-driven systems. The FSFRI+\loneAC~controller also compensates for time-varying disturbances during human--robot interaction.}

The neuromuscular responses observed during walking experiments provide insight into subject adaptation to applied perturbations. \hl{No statistically significant effect of perturbation magnitude on calf muscle activation was detected.} 
The \hl{EMG findings} were accompanied by measurable changes in gait mechanics. Modulation of step time and step length (Table~\ref{tab:gait_parameters}) under increasing anterior waist-pull perturbations demonstrates the sensitivity of temporal and spatial gait parameters to external perturbations.  \textcolor{black}{The \hl{descriptive decreases in mean} step time and step length under the high-force perturbation condition should be carefully considered in the context of rehabilitation training. Although the high-force condition was useful for evaluating the controller under a challenging dynamic walking condition, it should not be interpreted as a universally appropriate rehabilitation intensity. Excessive perturbation magnitude may alter natural gait timing and reduce walking periods, which could be undesirable for individuals with neurological impairments, balance deficits, or limited endurance. Therefore, perturbation intensity should be individualized and progressively adjusted based on human subject tolerance, gait quality, stability, and rehabilitation goals. Future clinical implementation should incorporate real-time safety monitoring, gait-quality assessment, and clear criteria for reducing perturbation magnitude when excessive gait shortening, instability, fatigue, or discomfort is observed.}

\textcolor{black}{Safety, comfort, and ergonomic usability are important considerations for translating the proposed CPR toward clinical rehabilitation applications. In the current study, multiple safety measures were incorporated, including a mechanical breakaway rope to limit excessive cable force, emergency stop switches accessible to both the participant and experimenter, software limits on actuator commands, and a safety harness during walking experiments. These features were intended to reduce risk during perturbation delivery and human-robot interaction. Nevertheless, the present validation primarily focused on control performance and short-duration biomechanical characterization and did not systematically evaluate comfort during extended use or usability across diverse clinical populations. Future work will extend this platform toward longitudinal studies and clinical trials to assess participant-reported comfort, ergonomic refinement of the waist-belt attachment and cable-routing configuration, and evaluation in individuals with neurological impairments to ensure that the system can be used safely, comfortably, and effectively in rehabilitation settings.}

Several limitations should be acknowledged. First, \textcolor{black}{the current study only included young healthy subjects, which may not imply the similar outcomes from aging population or individuals with mobility deficits. Future studies with older adults or clinical population are needed to examine sustained effects on balance control under waist-pull perturbations.} Another limitation is that perturbations were applied in a single anterior direction, which may have increased predictability and enabled anticipatory adjustments. Future work may incorporate multi-directional perturbations by introducing additional CPR configurations to enable randomized perturbation directions. \hl{Although the order of the FSFRI and FSFRI+$\mathcal{L}_1$AC sessions was randomized, the five walking conditions within each session were not randomized and were instead applied progressively from lower to higher intensity for safety. Therefore, potential learning, adaptation, or fatigue effects across perturbation levels cannot be fully excluded. Future studies may use counterbalanced force-condition orders or separate test days to further isolate controller and perturbation-intensity effects.} Notably, the primary objective of this study was to evaluate the proposed controller under subject-induced disturbances. Having established reliable force regulation during standing and walking, subsequent studies will leverage this capability to investigate long-term balance adaptation during walking tasks.

\vspace{-2 mm}
\section{Conclusion}
\textcolor{black}{In the current study, we presented the mechatronics design, adaptive control development, and biomechanical characterization of a modular cable-driven pelvic robot (CPR) for potential perturbation-based balance research and rehabilitation training applications. The CPR was dynamically modeled from actuator voltage input to calibrated load-cell force output, and the identified model was used to develop the proposed $\mathcal{L}_1$ adaptive force controller. \hl{In simulation, FSFRI+$\mathcal{L}_1$AC outperformed PID, FSFRI, and $H_\infty$ controllers in force-tracking accuracy. In experiments, FSFRI+$\mathcal{L}_1$AC improved force-tracking accuracy compared with FSFRI and $H_\infty$ in static tests and with FSFRI during walking.} \hl{The system was further evaluated during walking using gait-cadence-based anterior perturbations.} Overall, the modular architecture and adaptive control framework establish the CPR as a robust platform for controlled perturbation-based balance assessment and rehabilitation research, while the observed gait changes under high-force perturbations highlight the need for individualized dosing, progressive training, and real-time safety monitoring in future clinical applications.}

\bibliographystyle{IEEEtran}
\bibliography{inc/Master2,inc/refs-pan,inc/refs-pan-new}
\vspace{-3.5 em}

\begin{IEEEbiography}    [{\includegraphics[width=1in,height=1.25 in,clip,keepaspectratio]{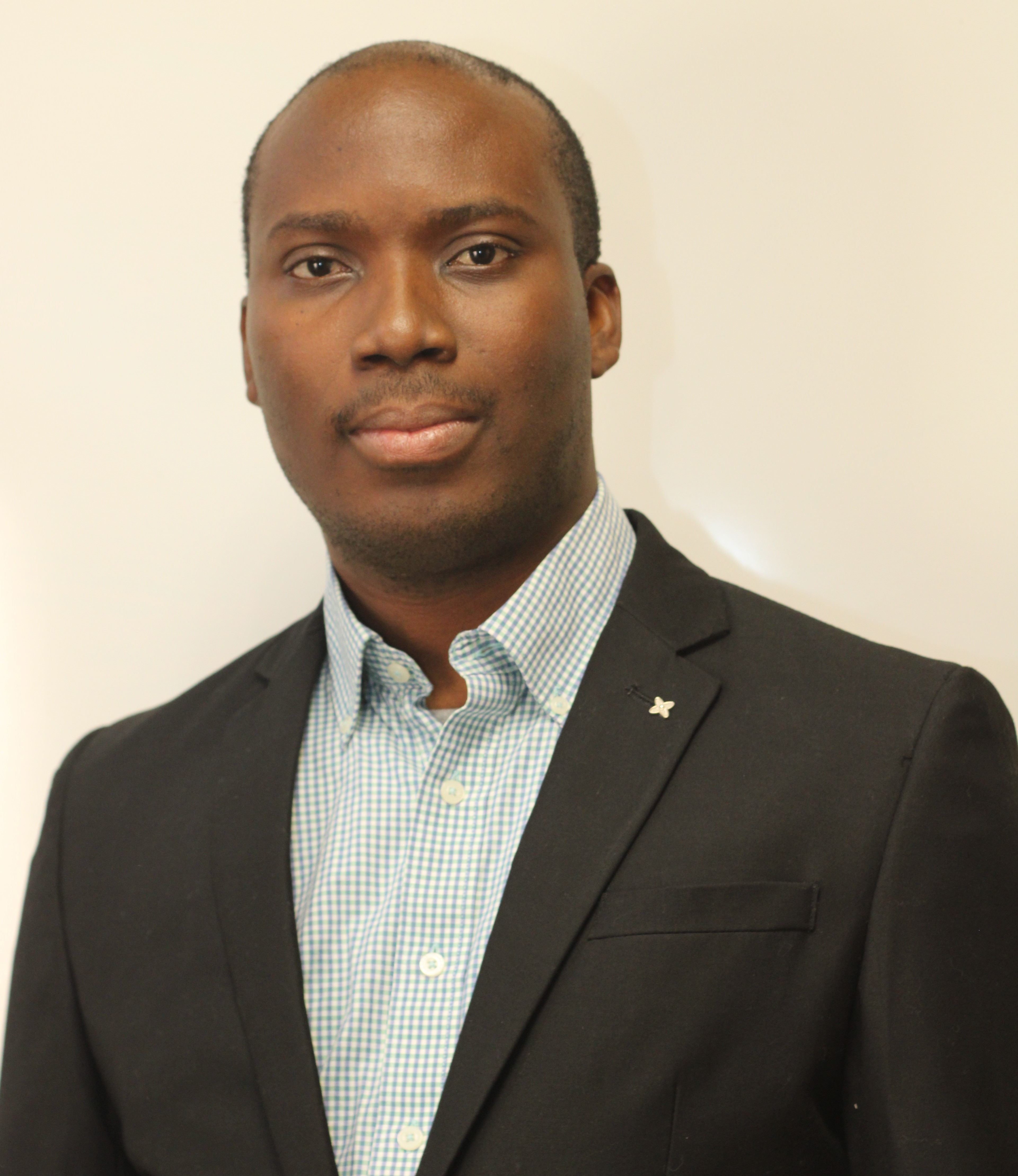}}] {Oluwasegun T. Akinniyi} (Graduate Student Member, IEEE) received the B.Sc. degree and M.Sc. degree in Electronic and Electrical Engineering from Obafemi Awolowo University, Ile Ife, Nigeria, in 2017 and 2021 respectively. He is currently pursuing the Ph.D. degree in Mechanical Engineering at the University of Alabama, Tuscaloosa, AL, USA. His current research interests include Rehabilitation Robotics, Bio-instrumentation, Biomedical Engineering, Human Biomechanics, and Embedded Systems.
\end{IEEEbiography}
\vspace{-2.5 em}

\begin{IEEEbiography}
[{\includegraphics[width=1in,height=1.25in,clip,keepaspectratio]{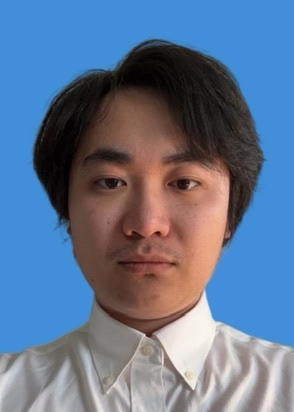}}]{Yun Chen} (Graduate Student Member, IEEE) received the B.S. degree in Theoretical and Applied Mechanics from Shanghai University, Shanghai, China, and the M.Sc. degree in Mechanical Engineering from the University of Hong Kong, Hong Kong, China. He is currently pursuing the Ph.D. degree in Mechanical Engineering with the Department of Mechanical Engineering, The University of Alabama, Tuscaloosa, AL, USA. His research interests include wearable robotics, rehabilitation engineering, human biomechanics, neuromuscular sensing and machine learning.
\end{IEEEbiography}

\begin{IEEEbiography}
[{\includegraphics[width=1in,height=1.25in,clip,keepaspectratio]{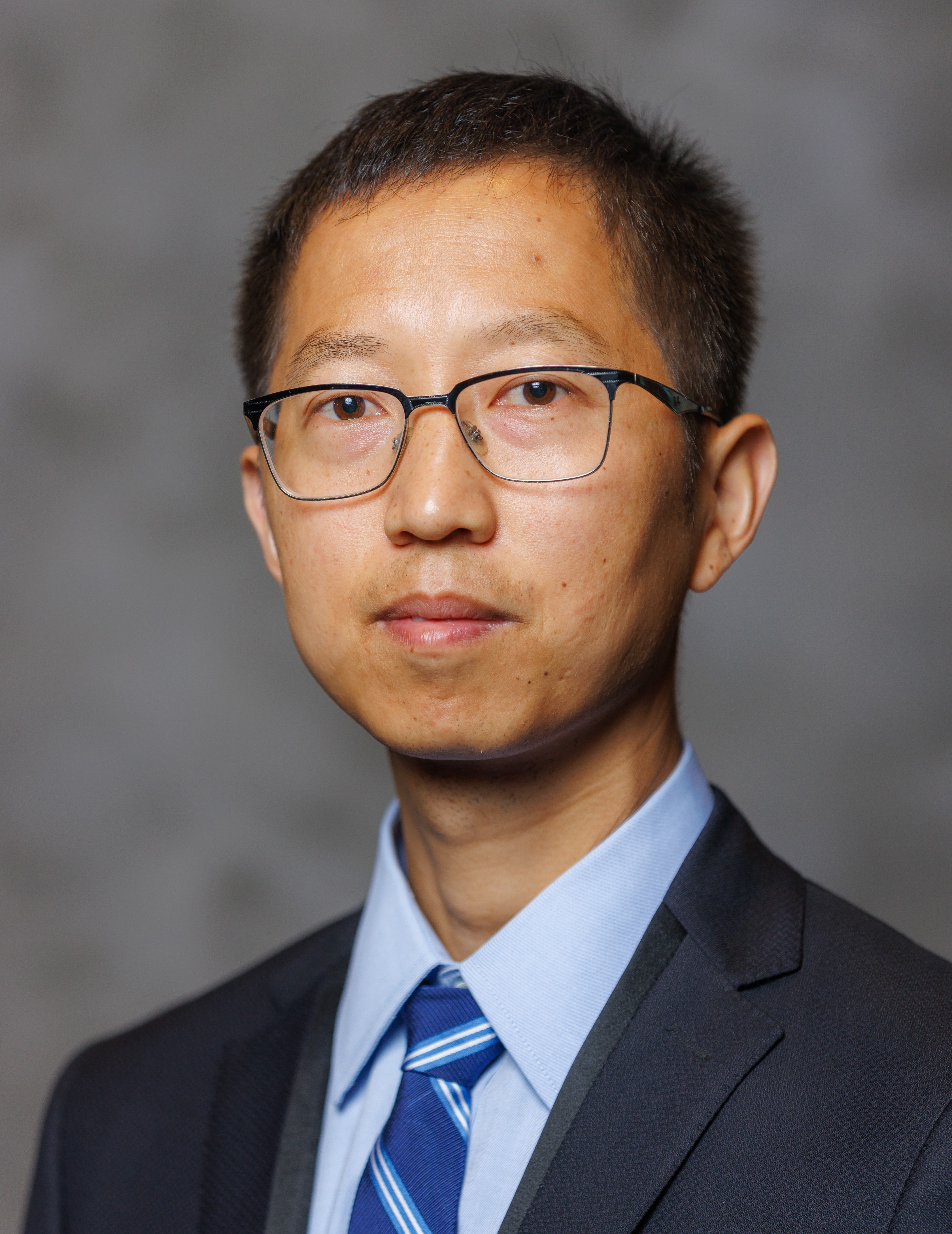}}]{Pan Zhao} (Member, IEEE) received the B.E. degree in automation and the M.S. degree in mechatronics engineering from Beihang University, Beijing, China, in 2009 and 2012, respectively, and the Ph.D. degree in mechanical engineering from the University of British Columbia, Vancouver, Canada, in 2018. He is currently an Assistant Professor with the Department of Aerospace Engineering and Mechanics, University of Alabama (UA), Tuscaloosa, AL, USA. Before joining UA, he was a Postdoctoral Researcher with the University of Illinois at Urbana– Champaign, Urbana, IL, USA. His research interests include robust adaptive control, learning-based control, autonomous systems, and aerial robotics.
\end{IEEEbiography}
\vspace{-2.5 em}

\begin{IEEEbiography}
[{\includegraphics[width=1in,height=1.25in,clip,keepaspectratio]{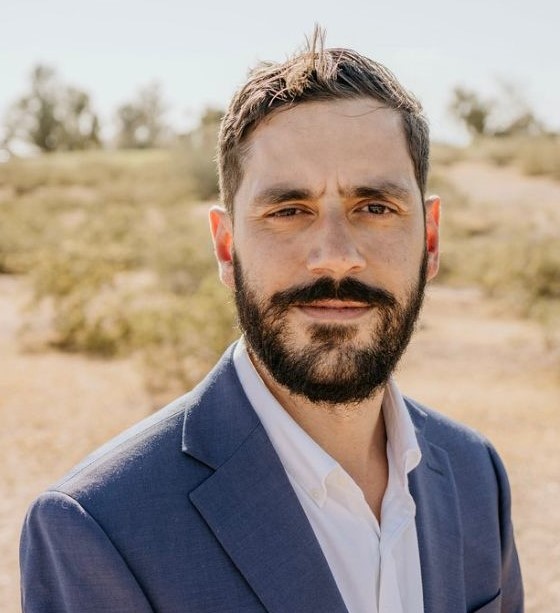}}]{Dario Martelli} received the M.S. degree in Biomedical Engineering from the University of Pisa, Pisa, Italy, in 2010, and the PhD. degree in Biorobotics at the Biorobotics Institute of Scuola Superiore Sant’Anna, in 2015. From 2015 to 2019, he was a Postdoctoral Fellow at the Department of Mechanical Engineering of Columbia University. From 2019 to 2023, he was an Assistant Professor at the Department of Mechanical Engineering of the University of Alabama. Since 2023, he has been a Senior Research Scientist at the Department of Orthopedics and Sport Medicine at the MedStar Health Research Institute. His research interests lie in the areas of rehabilitation robotics, biomechanics, and human movement analysis. 
\end{IEEEbiography}
\vspace{-2 em}

\begin{IEEEbiography}
[{\includegraphics[width=1in,height=1.25in,clip,keepaspectratio]{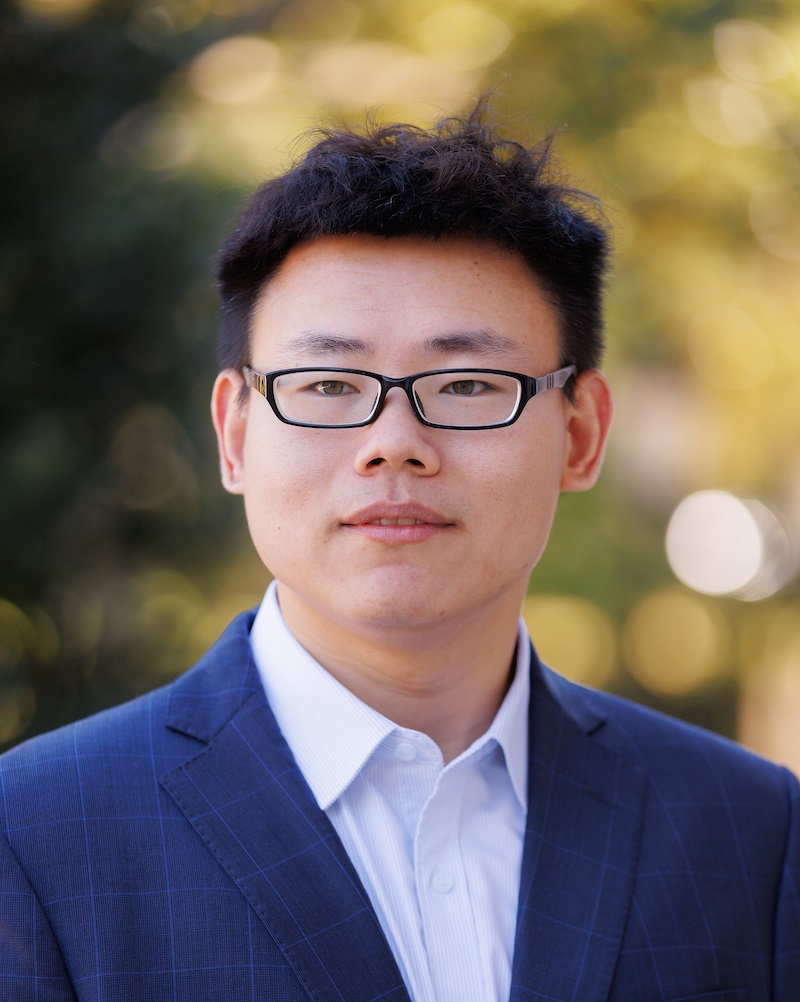}}]{Qiang Zhang} (Member, IEEE) received the B.S. degree in Mechanical Engineering and the M.S. degree in Mechatronics Engineering from Wuhan University, Wuhan, China, in 2014 and 2017, respectively, and the Ph.D. degree in Biomedical Engineering from the University of North Carolina at Chapel Hill, Chapel Hill, NC, USA, and North Carolina State University, Raleigh, NC, in 2021. From 2021 to 2023, he was an Advanced Rehabilitation Research and Training Postdoctoral Research Fellow in the Closed Loop Engineering for Advanced Rehabilitation with the Joint Department of Biomedical Engineering, UNC/NCSU. Currently, he is an Assistant Professor in the Department of Mechanical Engineering at the University of Alabama. His current research interests include Advanced Controls, Wearable Robotics and Control, Neuromuscular Modeling and Control, Biomedical Engineering, and Human Biomechanics.
\end{IEEEbiography}
\vfill
\end{document}

%% file: inc/definitions.tex
\def\pan#1{{\color{blue} Pan: #1}}

\def\trieq {\triangleq}

\newcommand{\norm}[1]{\left\lVert#1\right\rVert}

\newcommand{\infnorm}[1]{\left\lVert#1\right\rVert_\infty}
\newcommand{\linfnorm}[1]{\left\lVert#1\right\rVert_{\mathcal{L}_\infty}}
\newcommand{\lonenorm}[1]{\left\lVert#1\right\rVert_{\mathcal{L}_1}}

\def\lone{{\mathcal{L}_1}}

\def\lonew{${\mathcal{L}_1}$ }

\def \loneAC {$\lone$AC}

\def\nt {\textup{n}}

\def\tilx{\tilde{x}}

\def\xin{x_\textup{in}}

\def\xr{x_\textup{r}}

\def \rt {\textup{r}}

\def\mbR{\mathbb{R}}

\def\mbZ{\mathbb{Z}}

\def\mcC{{\mathcal{C}}}

\def\mcC{\mathcal{C}}

\def\mcH{\mathcal{H}}

\def\mcG{\mathcal{G}}

\def \at {\textup{a}}

\def\mbZ{\mathbb{Z}}

\theoremstyle{definition}  
\theoremstyle{definition} 
\newtheorem{assumption}{Assumption}
\theoremstyle{remark}  
\newtheorem{remark}{Remark}